\documentclass[aps,physrev,reprint,amsmath,amssymb,floatfix,longbibliography]{revtex4-2}
\usepackage{graphicx}
\usepackage{hyperref}
\hypersetup{hidelinks,pdftitle={Training thermodynamic computers by backpropagation},pdfauthor={Huilin Wang and Weibing Deng}}
\graphicspath{{mnist_physical_figures/}}
\makeatletter

\def\set@listcomma@count#1{\let\@listcomma\@listcomma@comma}
\def\@listand{}
\makeatother
\begin{document}
\title{Training thermodynamic computers by backpropagation}
\author{Huilin Wang}
\email[Contact author: ]{wanghuilin@mails.ccnu.edu.cn}
\author{Weibing Deng}
\email[Contact author: ]{wdeng@mail.ccnu.edu.cn}
\affiliation{Key Laboratory of Quark and Lepton Physics (MOE) and Institute of Particle Physics, Central China Normal University, Wuhan 430079, China}
\date{December 22, 2026}
\begin{abstract}
Thermodynamic computers harness the natural stochastic evolution of interacting physical degrees of freedom as a route to low-dissipation computation. Gaussian equilibrium mappings solve linear problems, but in thermodynamic computers, learning physical interactions for nonlinear, finite-time tasks has relied on black-box search or trajectories supplied by a digital teacher. Here, we show that backpropagation through simulated stochastic trajectories learns reciprocal physical interactions directly from task labels, without prescribing intermediate states. The same backward calculation predicts the causal linear response of the terminal loss to weak force perturbations applied during computation, a prediction verified by force-pulse tests in forward simulations. Once trained, the system recognizes full-pixel MNIST digits by autonomous stochastic relaxation under fixed interactions, even when input information can reach the outputs only through unconstrained hidden dynamics. At matched mean relaxation-core heat, training under noise improves recognition and suppresses fluctuations in the score difference between competing digits. For an assumed room-temperature realization and an illustrative cost of 1~pJ per operation, we estimate the relaxation-core heat per decision to be roughly $5\times10^6$ times below the multiply--accumulate energy of a digital network of the same size. Backpropagation thus provides a direct, response-based route to programming nonequilibrium thermodynamic hardware.
\end{abstract}
\maketitle
\raggedbottom

\begin{figure*}[t]
\centering\includegraphics[width=\textwidth]{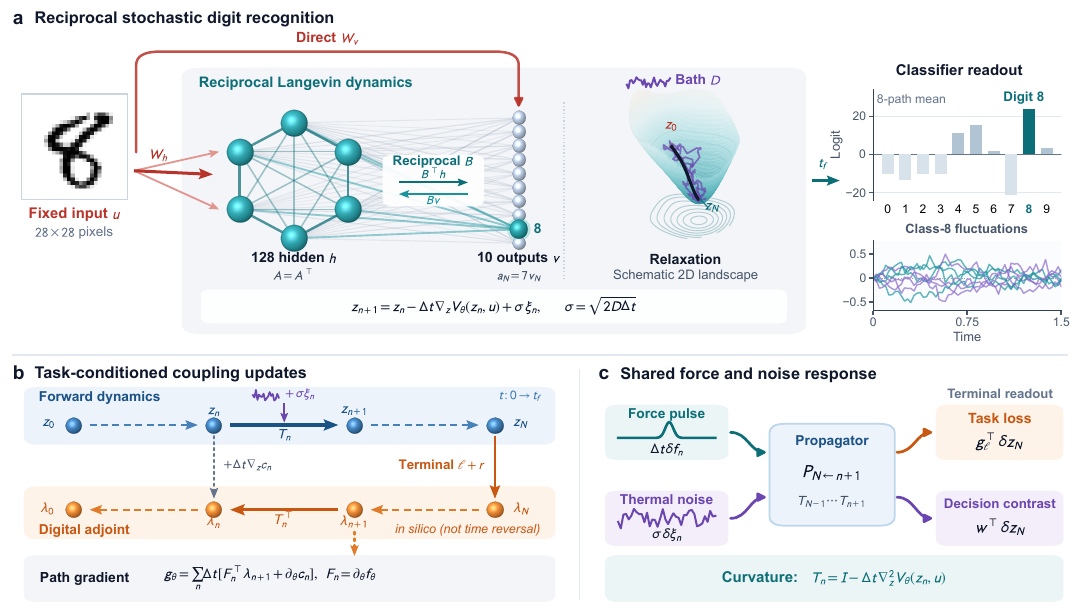}
\caption{\textbf{Direct task learning through reciprocal stochastic dynamics.} (a) An MNIST image drives 128 hidden and ten output variables. Symmetric $A$ and reciprocal $B$ connect evolving states; the full model retains $W_v$, removed in the hidden-route control. Six representative hidden variables illustrate dense $A$ with $A_{ii}=0$; input arrows and pale links denote dense maps and couplings. Output--output coupling is absent. Geometry and shading are schematic. Bars show eight-path mean logits for reference seed 123, test image 84; the inset shows class-8 path fluctuations after subtracting the mean at each time. (b) Terminal task and state costs initialize the digital adjoint; running costs enter both its recurrence and the gradient. Here $F_n=\partial_\theta f_\theta$; averaging the path derivative gives Eq.~(\ref{eq:gradient}). (c) Force and noise increments share $P_{N\leftarrow n+1}$, with terminal projections $g_\ell=\nabla_{z_N}\ell(Rz_N,y)$ and $w$ for loss and decision contrast (margin). The backward calculation is digital, not a reversal of physical motion.}
\label{fig:principle}
\end{figure*}

\section{Introduction}
Thermodynamic computing seeks to reduce the energy cost of computation by using the natural dynamics of a physical system to process information~\cite{Aifer2024ThermodynamicLinearAlgebra,Melanson2025ThermodynamicComputing}. Interacting degrees of freedom evolve under physical forces and thermal fluctuations, and the resulting state encodes the answer to a task. The interactions therefore determine how the system transforms an input into an output. In a physical implementation, these interactions allow the system to carry out the task without digitally calculating its successive states. This prospect of replacing numerical operations with physical evolution makes learning suitable interactions a central step toward useful thermodynamic computation.

Thermodynamic implementations of Gaussian sampling and matrix inversion exploit the relation between physical interactions and equilibrium statistics~\cite{Aifer2024ThermodynamicLinearAlgebra,Melanson2025ThermodynamicComputing}; in these Gaussian implementations, computation is restricted to linear algebra. Finite-time Langevin models extend this paradigm to nonlinear tasks by reading the state at a prescribed time rather than waiting for equilibration~\cite{WhitelamCasert2026Nonlinear,Whitelam2026GenerativeThermodynamic}. However, learning high-dimensional physical couplings in this nonequilibrium regime remains challenging. Whitelam and Casert selected couplings by genetic search directly from image labels~\cite{WhitelamCasert2026Nonlinear}, but for ten-class MNIST this black-box search required about $10^{13}$ simulated trajectories, compared with fewer than $10^{6}$ for gradient-based training~\cite{Whitelam2026TrainingThermodynamic}. Whitelam subsequently reduced the number of simulated training trajectories using gradient descent in a teacher--student scheme~\cite{Whitelam2026TrainingThermodynamic}, where a pretrained digital neural network supplies target trajectories for the physical student to imitate. Although sample-efficient, prescribing intermediate trajectories from a digital teacher constrains how the physical dynamics can route and transform information internally, leaving open how to train reciprocal finite-time dynamics directly from terminal task labels alone.

Here, we use backpropagation through time~\cite{RumelhartHintonWilliams1986Backprop,Werbos1990BPTT} to train finite-time thermodynamic computers directly from task examples while preserving reciprocal physical interactions throughout computation. In digital simulation, an input drives a stochastic trajectory whose terminal readout defines the task objective; differentiating this objective through the sampled Langevin dynamics yields exact pathwise gradients for updating the couplings and biases~\cite{Glasserman1991GradientEstimation,Schulman2015StochasticComputationGraphs,Li2020ScalableSDEGradients} without prescribing intermediate hidden states. Parameterizing the forces through a scalar potential enforces reciprocity automatically, and once trained, the fixed interactions execute inference purely through forward stochastic evolution. Beyond supplying parameter updates, we show that the backward adjoint encodes the causal linear response of the computation to both weak force perturbations and thermal fluctuations, and verify this prediction directly via controlled force pulses. We demonstrate the framework on full-pixel handwritten-digit recognition~\cite{LeCun1998GradientBasedLearning,LeCunMNIST}---including a reciprocal hidden-only route with no direct input--output couplings---and show in a paired noise-adaptation study that, at matched mean relaxation-core heat, training under thermal noise improves recognition while suppressing decision fluctuations.

Learning in physical systems has also been developed through equilibrium propagation and hybrid physical backpropagation~\cite{ScellierBengio2017EquilibriumPropagation,Wright2022DeepPhysical}, and backpropagation through time has been used to train networks of dynamical devices modeled by stochastic digital twins~\cite{Manneschi2025NoiseAware}. Here, deriving the forces from a reciprocal potential ties the forward propagation of physical perturbations directly to the backward propagation of task sensitivity, placing interaction design and causal response evaluation within a single trajectory-based framework. The remainder of the paper is organized as follows: Sec.~\ref{sec:model} formulates the reciprocal Langevin model, direct learning rule, and linear-response identity; Sec.~\ref{sec:marginresponse} derives the thermal-fluctuation bound; Secs.~\ref{sec:results} and \ref{sec:energy} present the recognition controls, pulse-response tests, noise-adaptation results, and core-energy scale; Sec.~\ref{sec:scope} discusses physical implications and implementation boundaries; and Sec.~\ref{sec:training} summarizes training and evaluation protocols.

\section{Physical model and direct training}
\label{sec:model}
Our thermodynamic computer consists of interacting continuous variables in contact with a thermal bath (Fig.~\ref{fig:principle}). The input is held fixed during each computation, while hidden and output variables evolve from a prescribed initial state. Their state at a specified readout time encodes the answer. We describe the dynamics and readout first, then derive the learning rule and its physical response interpretation.

\begin{samepage}
\subsection{Langevin dynamics and reciprocal interactions}
Writing $z=(h,v)$ for the hidden variables $h$ and output variables $v$, we describe their motion at fixed input $u$ by the overdamped Langevin equation
\begin{equation}
 dz_t=f_\theta(z_t,u)\,dt+\sqrt{2D}\,dW_t,
 \label{eq:langevin}
\end{equation}
\end{samepage}
where $W_t$ is a standard vector Wiener process. We use units in which the mobility is one, so that $D=k_BT$. The force $f_\theta$ determines the systematic motion, while the thermal term generates fluctuations around it. The parameters $\theta$ are the couplings and biases that we adjust during learning.

For reciprocal operation, the force derives from a potential, $f_\theta=-\nabla_zV_\theta$. We use
\begin{equation}
 \begin{aligned}
 V_\theta(z,u)={}&\frac12\|z\|^2+\frac q4\sum_i z_i^4-\frac12h^\top Ah-h^\top Bv\\
 &-(W_h^\top u+b_h)^\top h-(W_v^\top u+b_v)^\top v.
 \end{aligned}
 \label{eq:potential}
\end{equation}
The local quadratic and quartic terms confine the variables, with fixed $q>0$ providing a nonlinear restoring force. The symmetric matrix $A$, with zero diagonal, couples hidden variables, and $B$ couples hidden and output variables. The input acts through $W_h$ and $W_v$, together with biases $b_h$ and $b_v$. There are no output--output couplings. Each internal coupling acts on both connected variables: the term $-B_{ij}h_iv_j$ produces forces $B_{ij}v_j$ and $B_{ij}h_i$ on its two ends. Reciprocity is therefore built into the parameterization, rather than imposed as a separate training objective.

In digital simulation, we generate trajectories using the Euler--Maruyama update
\begin{equation}
 z_{n+1}=z_n+\Delta t\,f_\theta(z_n,u)+\sqrt{2D\Delta t}\,\xi_n,
 \label{eq:step}
\end{equation}
where the $\xi_n$ are independent standard Gaussian vectors. Starting from a prescribed initial state, the system evolves for $N$ steps before a fixed mapping $Rz_N$ is read at time $t_f=N\Delta t$. Learning changes the interactions that generate this evolution; it does not prescribe the intermediate states. The gradients derived below apply to this finite-step stochastic computation.

All final reference models operate with reciprocal interactions. The reference training protocol includes a nonreciprocal warm start, in which the outputs do not act back on the hidden variables (Supplemental Material, Sec.~S1), whereas the reciprocal controls preserve reciprocity throughout training and reach comparable accuracy (Sec.~\ref{sec:results}). These protocols are specified in Sec.~\ref{sec:training}.

\subsection{Digit recognition and finite-time readout}
We demonstrate the method using MNIST hand\-written-digit recognition, with ten classes corresponding to the digits 0--9. Each $28\times28$ image supplies all 784 normalized pixels as the fixed input $u$, without a separate learned feature extractor. The thermodynamic computer contains $H=128$ hidden variables and $K=10$ output variables, one for each digit class. The image acts on the dynamical variables through the learned input couplings, while the internal interactions shape their collective response.

For each image, the hidden and output variables start from zero and evolve under the Langevin dynamics with the input held fixed. In the reference classifier, the system is read after $N=60$ steps, at $t_f=1.5$ in the model's time units. The terminal output variables determine the ten class scores,
\[
 a_N=Rz_N=7v_N,\qquad R=7[0,I_K].
\]
For the reference recognition results, we average these scores over eight independent stochastic trajectories and assign the image to the class with the largest mean score. Thus, recognition is determined by the relative output values reached at a prescribed time. Learning adjusts the interactions that produce these values; the intermediate states are generated by the dynamics itself.

The full model retains both input--hidden and input--output couplings. To test the computational role of the hidden variables, we also train a reciprocal control with $W_v=0$, so that input information must reach the outputs through the hidden variables. A separate noise-adaptation study evaluates individual-trajectory predictions to examine how thermal fluctuations affect a decision. The operating parameters and training and evaluation protocols are specified in Sec.~\ref{sec:training}.

\subsection{Task objective and backpropagation}
\label{sec:backprop}
Training determines how the interactions should change so that the terminal readout better matches the image label. For each training image, we generate one stochastic trajectory using the current parameters and a fresh noise realization. We minimize the expected objective
\begin{equation}
 \begin{aligned}
 J(\theta)=\mathbb E_{u,y,\xi}\Bigl[&\ell(Rz_N,y)+r(z_N)\\
 &+\sum_{n=0}^{N-1}\Delta t\,c_\theta(z_n,u)\Bigr].
 \end{aligned}
 \label{eq:objective}
\end{equation}
The expectation is over training examples and thermal noise. The classification loss evaluates the answer produced by the trajectory, while the additional terms regulate the states and forces used to produce it.

For digit recognition, we use cross-entropy, $\ell(a,y)=-a_y+\log\sum_k e^{a_k}$, where $y$ is the correct class. The terminal state penalty is $r(z)=\beta(\|h\|^2/H+\|v\|^2/K)$, and the running force penalty is $c_\theta(z,u)=\alpha\|f_\theta(z,u)\|^2/(H+K)$. Their strengths are set by $\beta$ and $\alpha$. These penalties enter the same objective as the classification loss, so learning accounts for their effects along with task performance. The force penalty is a training regularizer; relaxation heat is evaluated separately in Sec.~\ref{sec:energy}.

Backpropagation connects this objective to the interactions through the sequence of Langevin updates. During differentiation, we hold the sampled Gaussian increments fixed and follow how a parameter change would alter the resulting trajectory. For differentiable forces and losses, fixed additive noise, and parameter-independent preparation and readout, let $\lambda_n$ denote the sensitivity of the remaining trajectory objective to $z_n$. Applying the chain rule backward gives
\begin{equation}
 \begin{aligned}
 \lambda_N&=R^\top[\operatorname{softmax}(Rz_N)-e_y]+\nabla r(z_N),\\
 \lambda_n&=T_n^\top\lambda_{n+1}+\Delta t\,\nabla_z c_\theta(z_n,u),\\
 T_n&=I+\Delta t\,\partial_z f_\theta(z_n,u).
 \end{aligned}
 \label{eq:backprop}
\end{equation}
Here $e_y$ is the one-hot label vector. The mismatch between the predicted class scores and the label initializes the task contribution to $\lambda_N$. Each earlier step carries this sensitivity backward through the dynamics and adds the local running-cost contribution. Holding the noise fixed for this calculation does not remove thermal fluctuations: they determine the trajectory along which the derivative is evaluated.

A parameter affects the objective by changing the forces encountered along that trajectory. Summing these force changes, weighted by their downstream sensitivities, gives
\begin{equation}
 \begin{aligned}
 \partial_{\theta_a}J=\mathbb E_{u,y,\xi}\sum_{n=0}^{N-1}\Delta t\Bigl[
 &\lambda_{n+1}^{\top}\partial_{\theta_a}f_\theta(z_n,u)\\
 &+\left.\partial_{\theta_a}c_\theta(z_n,u)\right|_{z_n}\Bigr].
 \end{aligned}
 \label{eq:gradient}
\end{equation}
The first term measures how a parameter-induced force change affects the subsequent computation. The second accounts for the explicit parameter dependence of the running cost at fixed state. Both are required when the objective includes the force penalty. Under the regularity conditions allowing differentiation under the expectation, this identity is exact for the implemented Euler--Maruyama path measure.

For reciprocal forces, $T_n=I-\Delta t\,\nabla_z^2V_\theta$: the curvature of the potential that governs the computation also governs the propagation of perturbations and task sensitivity. Backpropagation therefore supplies a task-dependent measure of how each interaction influences the computation. We average the sampled gradients over a minibatch and use a digital optimizer to update the couplings and biases. The backward calculation is performed in the simulation; after training, the interactions remain fixed and inference requires only the forward stochastic evolution.

\subsection{Reciprocal coupling updates and physical response}
The coupling $B_{ij}$ acts on both the hidden variable $h_i$ and the output variable $v_j$. In reciprocal operation, its potential term $-B_{ij}h_iv_j$ contributes the forces $B_{ij}v_j$ and $B_{ij}h_i$, respectively. Its gradient therefore contains contributions from both variables:
\begin{equation}
 \begin{aligned}
 \frac{\partial J}{\partial B_{ij}}
 =\mathbb E_{u,y,\xi}\sum_{n=0}^{N-1}\Delta t\Bigl[
 &\lambda_{h_i,n+1}v_{j,n}+\lambda_{v_j,n+1}h_{i,n}\\
 &+\left.\frac{\partial c_\theta}{\partial B_{ij}}\right|_{z_n}\Bigr].
 \end{aligned}
 \label{eq:coupling}
\end{equation}
The first term measures the effect of changing the hidden force on the remaining objective, and the second measures the corresponding effect of changing the output force. The last term accounts for the explicit dependence of the running cost on the coupling. We average these contributions over sampled trajectories and use the resulting gradient to update the single shared parameter $B_{ij}$, preserving the reciprocal interaction. The update thus depends on both the states encountered during computation and their influence on the task.

As noted above, the response to a perturbation is governed by the curvature of the potential along the operated trajectory. A state perturbation at step $n$ reaches the terminal readout through the ordered product $P_{N\leftarrow n}=T_{N-1}\cdots T_n$. For the terminal classification loss alone, the corresponding backward sensitivity is
\begin{equation}
 \lambda_n^\ell=P_{N\leftarrow n}^{\top}R^\top\nabla_a\ell(Rz_N,y).
 \label{eq:transport}
\end{equation}
The forward propagation of a perturbation and the backward propagation of task sensitivity therefore depend on the same sequence of local response matrices. Backpropagation computes this sensitivity along the stochastic trajectory used for the task.

We test this response by applying weak force pulses to the trained dynamics while keeping all parameters fixed. For a fixed labeled input, an additional force $\epsilon e$ during step $n$ produces a displacement $\Delta t\,\epsilon e$ in the next state. The predicted change in the expected terminal loss is
\begin{equation}
 \begin{aligned}
 &\left.\frac{d}{d\epsilon}\mathbb E_\xi\!\left[\ell(Rz_N^{(n,\epsilon)},y)\right]\right|_{\epsilon=0}\\
 &\qquad=\Delta t\,\mathbb E_\xi\!\left[(\lambda^\ell_{n+1})^\top e\right],
 \end{aligned}
 \label{eq:pulse}
\end{equation}
where $z_N^{(n,\epsilon)}$ is the terminal state of the perturbed trajectory. Here $\lambda^\ell$ differentiates the classification loss alone; the trained forces remain unchanged. Paired simulations with opposite pulses and shared noise verify this prediction in Fig.~\ref{fig:response}.

The noise-averaged backward sensitivity consequently specifies how an intervention during computation changes the expected task loss. Coupling gradients accumulate these responses in the force directions generated by each interaction, together with the explicit cost contribution. The same response matrices determine how thermal fluctuations propagate to the readout, linking the training rule to the noise sensitivity of the trained computer.

\section{Response to thermal fluctuations}
\label{sec:marginresponse}
A force pulse displaces the state at one step and changes the final classification loss as predicted by Eq.~(\ref{eq:pulse}); this prediction is tested in Sec.~IV.B. Thermal noise also displaces the state, but at every step and in a random direction. To see how these displacements affect recognition, we present the same image $u$ repeatedly and follow the difference $m$ between the score of the correct digit $y$ and that of its closest rival $r$. We choose $r$ as the highest-scoring incorrect digit in the noise-free run and keep it fixed, so that every run compares the same two digits. Their score difference, which we call the margin, is $m=w^\top z_N$, with $w=R^\top(e_y-e_r)$. A change in a noise increment propagates to the readout through the same dynamics as a force pulse. Backpropagation therefore uses the same step matrices $T_n^\top$ as in the pulse test, but starts from the margin rather than the classification loss:
\begin{equation}
\mu_N=w,\quad \mu_n=T_n^\top\mu_{n+1},\quad
\nabla_{\xi_n}m=\sqrt{2D\Delta t}\,\mu_{n+1}.
\label{eq:noisegradient}
\end{equation}
Equation~(\ref{eq:noisegradient}) identifies when and in which directions a small thermal displacement most strongly changes the margin. To relate this sensitivity to the variation across runs, we sum its squared magnitude over the independent Gaussian increments. For a square-integrable margin with square-integrable noise gradient, the Gaussian Poincar\'e inequality~\cite{Chatterjee2009Poincare} gives
\begin{equation}
\operatorname{Var}_\xi(m\mid u)\leq
2D\Delta t\,\mathbb E_\xi\!\left[\sum_{n=0}^{N-1}\|\mu_{n+1}\|^2\right].
\label{eq:mainbound}
\end{equation}
Thus the response to a perturbation at one step also provides, when accumulated over the trajectory, a bound on how much the two digit scores fluctuate relative to one another. The bound concerns the margin, not the probability of a wrong decision. We therefore test the effect of training on both the margin variance and the recognition accuracy (Fig.~\ref{fig:noise}).

\section{Learning to recognize digits}
\label{sec:results}
\subsection{Handwritten digit recognition with reciprocal interactions}
\begin{figure*}[t]
\centering\includegraphics[width=.88\textwidth]{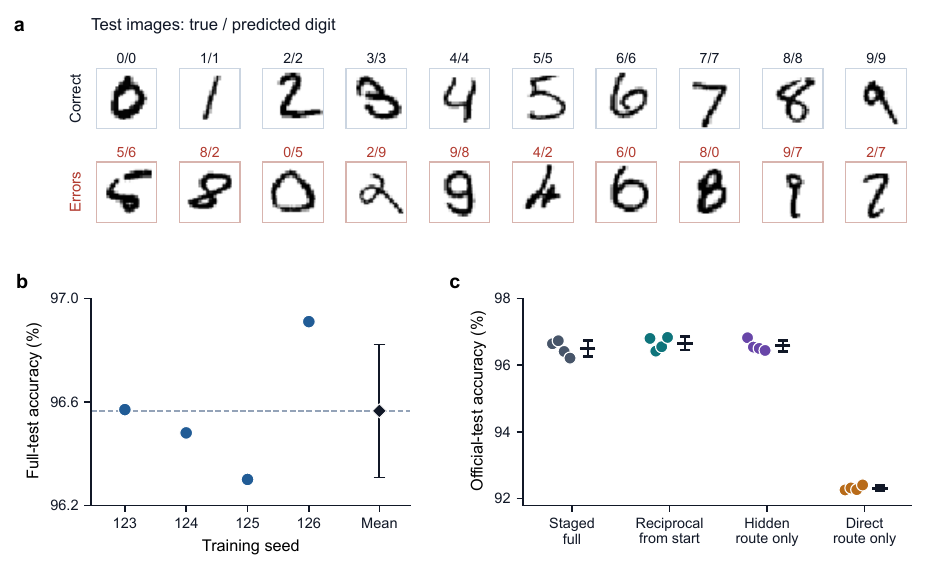}
\caption{\textbf{Digit recognition and reciprocal controls.} (a) True/predicted labels for the first correct example of each digit and the first ten errors in test order (reference seed 123). The two rows do not represent error frequencies. (b) Reference accuracies on 10,000 images; diamond and bar, mean and seed SD. (c) A separate four-seed paired study with the same eight-path readout. Points are runs; black marks are means and seed SD. Axes in (b,c) have different restricted ranges.}
\label{fig:recognition}
\end{figure*}

We showed the trained thermodynamic computer an MNIST image and read its ten outputs at the prescribed time. For each image, we averaged each output over eight independent trajectories and took the digit with the largest mean score as the prediction. Figure~\ref{fig:recognition}(a) shows what this looks like for the handwritten digits 0 through 9. The same computer correctly identifies one handwritten 5 but reads another as a 6. Across the 10,000 official test images, four independently trained reference classifiers achieved a mean accuracy of $96.57\%$ [Fig.~\ref{fig:recognition}(b); between-run standard deviation, 0.26 percentage points], with validation selection and retrospective evaluation details summarized in Sec.~\ref{sec:training}.

What role do the hidden variables play in recognizing a digit? In the reference computer, an input pixel can act on an output both directly and through the hidden variables. We separated these routes in a second, four-seed paired comparison, imposing reciprocity from the start of training [Fig.~\ref{fig:recognition}(c)]. With both routes available, mean accuracy was $96.65\%$, matching the staged warm-start protocol ($+0.15$ percentage points across paired seeds) and confirming that a nonreciprocal warm start is not required. Removing the direct input--output couplings ($W_v=0$) left accuracy at $96.58\%$, whereas removing the hidden variables dropped accuracy to $92.32\%$ (a paired hidden-route gain of $4.26$ percentage points across all four seeds; Supplemental Material, Sec.~S4.A). Thus a computer trained with reciprocal interactions learns effective nonlinear representations even when input information can reach the outputs only through unconstrained hidden dynamics.

\subsection{Testing the predicted response with a force pulse}
At what point can a change in a hidden variable still affect the output? To test the prediction of backpropagation, we held the trained couplings fixed and chose a single time step at which to apply a weak force, either to the hidden variables or to the outputs. We first ran the model without the pulse. From these trajectories, Eq.~(\ref{eq:pulse}) predicts the change in mean terminal classification loss per unit pulse amplitude: it is the backward sensitivity projected onto the force direction, averaged over trajectories and multiplied by the step duration. We then measured the same response in forward simulations. For each noise realization, we ran the model twice, applying pulses of equal amplitude in opposite directions while keeping the thermal noise identical. If $L_+$ and $L_-$ are the resulting mean per-trajectory losses, their difference divided by $2\epsilon$ gives the measured response to a pulse of amplitude $\epsilon$.

\begin{figure*}[t]
\centering\includegraphics[width=.78\textwidth]{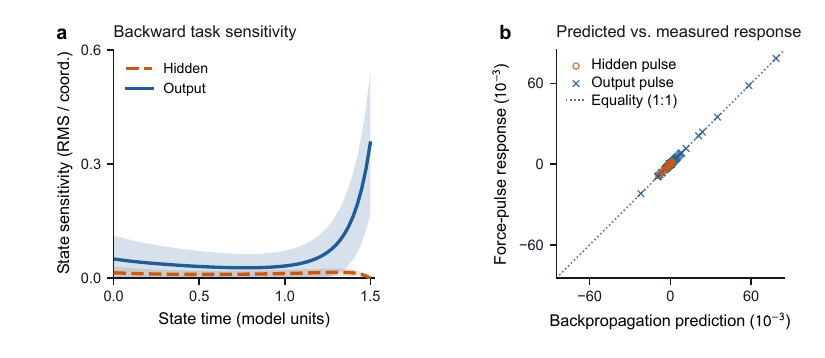}
\caption{\textbf{A force pulse tests the backward response.} (a) Hidden and output sensitivities to a state perturbation (per-coordinate RMS; mean and SD over four models). (b) Adjoint prediction versus paired central differences in mean per-path terminal loss from forward simulations for hidden-only and output-only pulses. Each model contributes 20 images, five times and four directions; $\epsilon=10^{-2}$. The dotted line denotes equality.}
\label{fig:response}
\end{figure*}

Figure~\ref{fig:response}(b) compares these two quantities for 1,600 image--pulse pairs across four trained models. For pulses applied to either hidden or output variables, backpropagation predicts both the sign and the magnitude of the measured response: across all four models, the maximum relative vector discrepancy between adjoint predictions and forward central differences drops from $3.1\times10^{-7}$ at $\epsilon=10^{-2}$ to $3.1\times10^{-9}$ at $\epsilon=10^{-3}$ (Supplemental Material, Sec.~S4.B), consistent with second-order central-difference convergence. The timing of a hidden pulse gives a particularly clear causal test [Fig.~\ref{fig:response}(a)]. An early pulse can change the forces that the hidden variables subsequently exert on the outputs. A pulse in the final Euler step still changes the hidden state, but the output update uses the state at the \emph{beginning} of that step. There is no later update through which the displacement can reach the readout. Both backpropagation and the paired simulations give exactly zero loss response in this case. The backward sensitivity thus identifies not only which force perturbations affect the task, but also when they can still do so.

\subsection{Training under noise stabilizes the difference between class scores}
Can training make a digit decision less sensitive to thermal noise without increasing the mean heat released by the computing core? We compared three ways of training the same reciprocal classifier: without noise, with noise throughout, and with noise introduced only during fine-tuning. All three were then operated at the same noise strength, $D=0.5$. For this evaluation we used a twofold finer time step, $\Delta t=0.0125$ ($N=120$), at the same readout time $t_f=1.5$; the accuracy gains over deterministic training remained positive in all five seeds when this step was halved to $\Delta t=0.00625$ ($N=240$; Supplemental Material, Sec.~S3.C). Within each of five paired training seeds, we adjusted a single force gain using mean relaxation-core heat alone and fixed it before evaluation. On the same 2,000 evaluation images, the mean heats of the adapted models differed from their deterministic-training controls by less than $0.15\%$. Here each trajectory produced its own prediction; unlike in Sec.~IV.A, we did not average outputs before assigning a digit.

\begin{figure*}[t]
\centering\includegraphics[width=.98\textwidth]{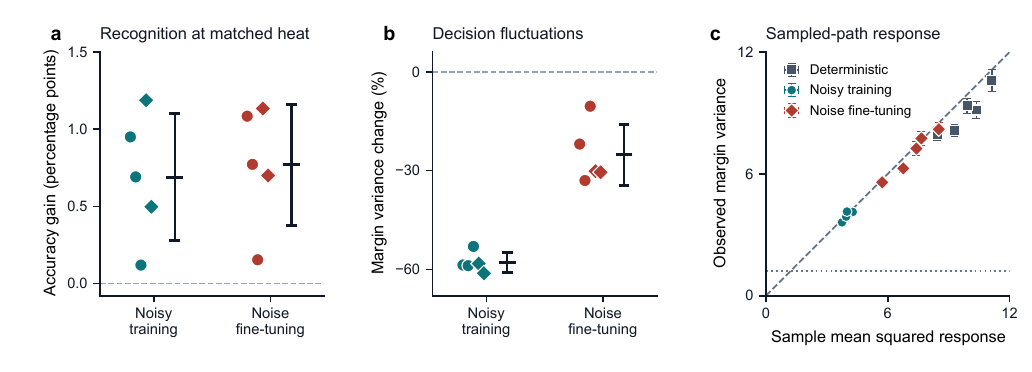}
\caption{\textbf{Adaptation at matched mean relaxation-core heat.} (a,b) Changes in single-path accuracy and fixed-rival margin variance at $D=0.5$ for five paired training seeds. Black marks denote the mean and seed SD. (c) For each of the 15 models, the axes compare the sample mean squared response and the observed margin variance (60 probe images, 64 paths per image). Bars are Monte Carlo standard errors. The dashed line marks equality; the dotted line is the variance contributed by the final noise increment, $2D\Delta t\|w\|^2$ (Supplemental Material, Sec.~S2).}
\label{fig:noise}
\end{figure*}

Training with noise throughout improved single-trajectory accuracy by 0.69 percentage points over deterministic training, with a gain in all five seeds [Fig.~\ref{fig:noise}(a)]. Yet the correct digit did not, on average, pull farther ahead of its rival. For each image, we followed the difference between the correct score and that of that model's strongest incorrect class in the noise-free run, keeping that rival fixed across trajectories. The mean margin \emph{decreased}, while its variance across repeated runs of the same image fell by $58\%$ on average [Fig.~\ref{fig:noise}(b)]. Introducing noise only during fine-tuning also improved accuracy, by 0.77 percentage points, but changed the scores differently: their mean separation grew and their variance fell by $25\%$. With each model evaluated against its own rival, better recognition under noise did not require a larger mean lead.

A thermal kick at any step can affect the final margin. For each sampled path we summed the squared sensitivities to the noise increments [Sec.~\ref{sec:marginresponse}] and compared their sample mean with the observed variance across paths [Fig.~\ref{fig:noise}(c)]. On these probes, the mean squared response was $59\%$ lower after training with noise throughout and $26\%$ lower after noise fine-tuning than after deterministic training. Across all 15 models, the path-averaged squared response tracks the observed margin variance closely, linking the reduced margin variance to suppressed trajectory sensitivity. Supplemental Material, Sec.~S4.C, reports the common-rival control and the finite-sample comparison with Eq.~(\ref{eq:mainbound}).

\section{Energy scale of the inference core}
\label{sec:energy}
Training is performed digitally, but the learned computation need not be. In a physical realization, the couplings could remain in place as successive images are presented, and each image would be classified by relaxation under those same interactions. The reference classifier in Sec.~IV.A makes one digit decision by averaging the outputs of eight trajectories. The outputs are averaged, but the heat released during the eight relaxations adds. With the input and potential held fixed, we estimate the heat released in each trajectory from the drop in potential energy between preparation and readout~\cite{Sekimoto2010StochasticEnergetics,Seifert2012StochasticThermodynamics}. In model units, this drop divided by the noise strength, $[V(z_0,u)-V(z_N,u)]/D$, had a sample mean of $6.14\times10^5$ at $D=0.003$, using eight archived trajectories per image for 8,000 images per reference classifier. To express this result in joules, we consider a physical realization with the same potential-to-noise ratio at 300 K, where $k_BT\simeq4.14\times10^{-21}\,\mathrm{J}$. The estimated mean heat per decision is therefore
\begin{equation}
Q_{\rm core}^{(8)}
\simeq 8(6.14\times10^5)k_BT
\simeq 2.03\times10^{-14}\,\mathrm{J}
\simeq 20\,\mathrm{fJ}.
\label{eq:energydecision}
\end{equation}

For a digital reference, a fully connected 784--128--10 network requires $784\times128+128\times10=101{,}632$ multiply--accumulate operations per image. At the illustrative cost of $1\,\mathrm{pJ}$ per operation used by Whitelam~\cite{Whitelam2026TrainingThermodynamic}, the arithmetic costs about $102\,\mathrm{nJ}$ per decision. Its ratio to the modeled eight-path relaxation heat is $A_{\rm core}\equiv E_{\rm MAC}/Q_{\rm core}^{(8)}\simeq5\times10^6$. The number of paths is itself a design choice. At the reference noise strength and readout time, mean accuracy on the four validation subsets was $96.45\%$ using a single path and $96.70\%$ using eight. Thus averaging eight outputs gained 0.25 percentage points on these subsets, while raising the estimated mean relaxation-core heat from $2.54$ to about $20\,\mathrm{fJ}$ per decision.

A device could reuse its trained couplings for every decision. Whether repeated use yields a net energy saving depends on the cost of preparing, driving and reading the device as well as its relaxation heat, compared with the cost of arithmetic and data movement in a digital classifier at comparable accuracy. Only a per-decision saving can repay any extra cost of training the thermodynamic model (Supplemental Material, Sec.~S5). The separate noise experiment in Sec.~IV.C shows what training can contribute at a given heat budget: changing how the couplings were learned improved recognition at comparable mean relaxation-core heat. The aim is not only to find a low-heat relaxation, but to train that relaxation to perform the computation.

\section{Discussion}
\label{sec:scope}
What changes when the digital teacher is removed is how the interactions are learned, not how the trained computer runs. In both teacher--student training~\cite{Whitelam2026TrainingThermodynamic} and our direct pathwise rule, the learned interactions govern autonomous forward dynamics at inference. By differentiating solely through the terminal readout, however, our framework frees the hidden variables to organize their own transient computational trajectories---a capability demonstrated concretely by the reciprocal hidden-only control ($W_v=0$) [Fig.~\ref{fig:recognition}(c)].
In our earlier work on generative thermodynamic computing, a reverse-path objective provided a local coupling update at each step~\cite{WangDeng2026OnlineLocal}; here the classification signal propagates backward from the readout.

This transient response viewpoint complements equilibrium and near-equilibrium learning~\cite{ScellierBengio2017EquilibriumPropagation,SajnokMatuszewski2026NEP}, physical backpropagation~\cite{Hermans2015TrainableHardware,Wright2022DeepPhysical,LopezPastorMarquardt2023HamiltonianEcho}, and nonequilibrium optimal control~\cite{Engel2023OptimalControl,LyuRayCrutchfield2026OptimalComputation}. Along a reciprocal trajectory, the same local curvature matrices $T_n=I-\Delta t\,\nabla_z^2V_\theta$ unify three seemingly distinct phenomena: how parameter updates propagate backward from the task objective, how an external force pulse applied at an intermediate time perturbs the readout, and how thermal noise accumulates into decision variance. Our noise-adaptation study makes this connection operational: training under thermal fluctuations throughout reduced the trajectory sensitivity to noise~\cite{SternMurugan2023PhysicalLearning,Stern2025PhysicalNetworks,Lim2021NoisyRNN} and the margin variance under both rival definitions (by 58\% and 54\%), whereas the sign of the mean shift depended on how the rival was chosen (Supplemental Material, Sec.~S4.C). Unlike thermodynamic schemes that sample from equilibrium energy models~\cite{Lockwood2026Blueprint}, read out time-averaged Gibbs-sampled Ising spins~\cite{Moore2026ScalingThermodynamicAI}, or train continuous-time analog generative dynamics via adversarial distribution matching~\cite{WangAchour2026AnalogDynamics}, our approach reads a transient state at a prescribed time and traces its exact causal sensitivity to earlier forces.

Several practical boundaries separate this proof-of-concept study from physical hardware deployment and define concrete directions for future work. First, our energy comparison in Sec.~\ref{sec:energy} isolates the intrinsic relaxation heat of the computing core against digital multiply--accumulate arithmetic; net system-level savings in a complete device will depend on input preparation, driving, reset, analog-to-digital readout, and digital memory movement, and any extra training overhead $\Delta E_{\rm train}$ must be amortized over $M\ge\Delta E_{\rm train}/\delta E_{\rm infer}$ inferences (Supplemental Material, Sec.~S5). Second, backward adjoints here are computed in digital simulation, so transferring learned couplings to analog hardware will face parameter mismatch, drift, and device variability. Notably, both the noise-adapted curvature stabilization demonstrated in Sec.~IV.C and the direct equivalence between training gradients and measurable force-pulse responses point toward hybrid workflows in which digital pretraining is combined with perturbation-based in-situ fine-tuning. Third, our 60-step, 784-pixel model uses dense couplings and stores full trajectories during training; scaling to deeper or higher-dimensional tasks will require structured or sparse physical connectivity, truncated or local adjoint approximations, and potentially integrating physical entropy production directly into the running cost.

More broadly, the framework is not specific to digit classification: within this Langevin class, changing the terminal objective simply alters the terminal adjoint $\lambda_N$, while the physical dynamics governs how task sensitivity propagates to every adjustable interaction. Direct trajectory backpropagation thus provides a general principle for programming nonequilibrium thermodynamic computers from the answer they must deliver, leaving the physical system itself to discover the computational path.

\section{Training and evaluation}
\label{sec:training}
We trained four reference classifiers on MNIST, using 48,000 images for training and 2,000 for validation in each run. For each training image, the hidden and output variables started at zero and evolved for 60 Langevin steps to the readout time $t_f=1.5$, with a fresh realization of the thermal noise ($D=0.003$). We differentiated the task objective through this trajectory and updated the couplings and biases with AdamW. The reference models used a nonreciprocal warm start followed by reciprocal training; the reciprocal controls in Sec.~IV.A matched the number of training examples and parameter updates across variants with differing parameter counts, imposing reciprocity from the first update. All models were selected by validation accuracy. For the full-test results in Sec.~IV.A, each image received one prediction obtained by averaging the ten output scores over eight trajectories and selecting the largest mean score; this full-test evaluation is retrospective because four overlapping development test subsets together covered 9,971 of the 10,000 official test images.

The noise study in Sec.~IV.C used five paired training seeds and a separate split of the MNIST training set. Within each seed, the three training protocols started from the same parameters and saw the same minibatches. We matched mean relaxation-core heat on the selection set and fixed the force gains before evaluation. On the 2,000 evaluation images, each trajectory produced its own prediction at $D=0.5$ ($\Delta t=0.0125$, $N=120$, $t_f=1.5$); accuracy was the fraction of these predictions that were correct, measuring single-path reliability rather than multi-path averaging. The Supplemental Material~\cite{SupplementalMaterial} gives the training schedules and data splits (S3), gradient checks (S1), finite-sample variance-bound and common-rival diagnostics (S4), and energy accounting details (S5).
\par
\onecolumngrid
\section*{Data and code availability}
MNIST is available via \href{https://doi.org/10.24432/C53K8Q}{UCI}~\cite{LeCunMNIST}. The plotting code used in this paper can be found at\newline\url{https://github.com/wanghuilin8/thermodynamic-backpropagation}~\cite{WangDeng2026FigureData}.

\begin{acknowledgments}
This work was supported by the National Key Research and Development Program of China (Grant No.~2024YFA1611003), the Fundamental Research Funds for the Central Universities (XJ2026002701), the Natural Science Foundation of Fujian Province (Grant No.~2026J0011623), and the 111 Project 2.0 (Grant No.~BP0820038).

We acknowledge the use of \href{https://chatgpt.com/}{ChatGPT} to improve the language and clarity of this manuscript.
\end{acknowledgments}
\twocolumngrid

\nocite{Mohamed2020MonteCarloGradients,WarrenAllen2012Malliavin,KlingerRotskoff2025ScoreShifted,AckleyHintonSejnowski1985BoltzmannMachine,Hutzenthaler2011EulerDivergence,LoshchilovHutter2019AdamW,Giles2008Multilevel}
\bibliography{references,mnist_backprop_full_references}

\begin{thebibliography}{39}%
\makeatletter
\providecommand \@ifxundefined [1]{%
 \@ifx{#1\undefined}
}%
\providecommand \@ifnum [1]{%
 \ifnum #1\expandafter \@firstoftwo
 \else \expandafter \@secondoftwo
 \fi
}%
\providecommand \@ifx [1]{%
 \ifx #1\expandafter \@firstoftwo
 \else \expandafter \@secondoftwo
 \fi
}%
\providecommand \natexlab [1]{#1}%
\providecommand \enquote  [1]{``#1''}%
\providecommand \bibnamefont  [1]{#1}%
\providecommand \bibfnamefont [1]{#1}%
\providecommand \citenamefont [1]{#1}%
\providecommand \href@noop [0]{\@secondoftwo}%
\providecommand \href [0]{\begingroup \@sanitize@url \@href}%
\providecommand \@href[1]{\@@startlink{#1}\@@href}%
\providecommand \@@href[1]{\endgroup#1\@@endlink}%
\providecommand \@sanitize@url [0]{\catcode `\\12\catcode `\$12\catcode `\&12\catcode `\#12\catcode `\^12\catcode `\_12\catcode `\%12\relax}%
\providecommand \@@startlink[1]{}%
\providecommand \@@endlink[0]{}%
\providecommand \url  [0]{\begingroup\@sanitize@url \@url }%
\providecommand \@url [1]{\endgroup\@href {#1}{\urlprefix }}%
\providecommand \urlprefix  [0]{URL }%
\providecommand \Eprint [0]{\href }%
\providecommand \doibase [0]{https://doi.org/}%
\providecommand \selectlanguage [0]{\@gobble}%
\providecommand \bibinfo  [0]{\@secondoftwo}%
\providecommand \bibfield  [0]{\@secondoftwo}%
\providecommand \translation [1]{[#1]}%
\providecommand \BibitemOpen [0]{}%
\providecommand \bibitemStop [0]{}%
\providecommand \bibitemNoStop [0]{.\EOS\space}%
\providecommand \EOS [0]{\spacefactor3000\relax}%
\providecommand \BibitemShut  [1]{\csname bibitem#1\endcsname}%
\let\auto@bib@innerbib\@empty
\bibitem [{\citenamefont {Aifer}\ \emph {et~al.}(2024)\citenamefont {Aifer}, \citenamefont {Donatella}, \citenamefont {Gordon}, \citenamefont {Duffield}, \citenamefont {Ahle}, \citenamefont {Simpson}, \citenamefont {Crooks},\ and\ \citenamefont {Coles}}]{Aifer2024ThermodynamicLinearAlgebra}%
  \BibitemOpen
  \bibfield  {author} {\bibinfo {author} {\bibfnamefont {M.}~\bibnamefont {Aifer}}, \bibinfo {author} {\bibfnamefont {K.}~\bibnamefont {Donatella}}, \bibinfo {author} {\bibfnamefont {M.~H.}\ \bibnamefont {Gordon}}, \bibinfo {author} {\bibfnamefont {S.}~\bibnamefont {Duffield}}, \bibinfo {author} {\bibfnamefont {T.}~\bibnamefont {Ahle}}, \bibinfo {author} {\bibfnamefont {D.}~\bibnamefont {Simpson}}, \bibinfo {author} {\bibfnamefont {G.}~\bibnamefont {Crooks}},\ and\ \bibinfo {author} {\bibfnamefont {P.~J.}\ \bibnamefont {Coles}},\ }\bibfield  {title} {\bibinfo {title} {Thermodynamic linear algebra},\ }\href {https://doi.org/10.1038/s44335-024-00014-0} {\bibfield  {journal} {\bibinfo  {journal} {npj Unconventional Computing}\ }\textbf {\bibinfo {volume} {1}},\ \bibinfo {pages} {13} (\bibinfo {year} {2024})}\BibitemShut {NoStop}%
\bibitem [{\citenamefont {Melanson}\ \emph {et~al.}(2025)\citenamefont {Melanson}, \citenamefont {Abu~Khater}, \citenamefont {Aifer}, \citenamefont {Donatella}, \citenamefont {Gordon}, \citenamefont {Ahle}, \citenamefont {Crooks}, \citenamefont {Martinez}, \citenamefont {Sbahi},\ and\ \citenamefont {Coles}}]{Melanson2025ThermodynamicComputing}%
  \BibitemOpen
  \bibfield  {author} {\bibinfo {author} {\bibfnamefont {D.}~\bibnamefont {Melanson}}, \bibinfo {author} {\bibfnamefont {M.}~\bibnamefont {Abu~Khater}}, \bibinfo {author} {\bibfnamefont {M.}~\bibnamefont {Aifer}}, \bibinfo {author} {\bibfnamefont {K.}~\bibnamefont {Donatella}}, \bibinfo {author} {\bibfnamefont {M.~H.}\ \bibnamefont {Gordon}}, \bibinfo {author} {\bibfnamefont {T.}~\bibnamefont {Ahle}}, \bibinfo {author} {\bibfnamefont {G.}~\bibnamefont {Crooks}}, \bibinfo {author} {\bibfnamefont {A.~J.}\ \bibnamefont {Martinez}}, \bibinfo {author} {\bibfnamefont {F.}~\bibnamefont {Sbahi}},\ and\ \bibinfo {author} {\bibfnamefont {P.~J.}\ \bibnamefont {Coles}},\ }\bibfield  {title} {\bibinfo {title} {Thermodynamic computing system for {AI} applications},\ }\href {https://doi.org/10.1038/s41467-025-59011-x} {\bibfield  {journal} {\bibinfo  {journal} {Nature Communications}\ }\textbf {\bibinfo {volume} {16}},\ \bibinfo {pages} {3757} (\bibinfo {year} {2025})}\BibitemShut {NoStop}%
\bibitem [{\citenamefont {Whitelam}\ and\ \citenamefont {Casert}(2026)}]{WhitelamCasert2026Nonlinear}%
  \BibitemOpen
  \bibfield  {author} {\bibinfo {author} {\bibfnamefont {S.}~\bibnamefont {Whitelam}}\ and\ \bibinfo {author} {\bibfnamefont {C.}~\bibnamefont {Casert}},\ }\bibfield  {title} {\bibinfo {title} {Nonlinear thermodynamic computing out of equilibrium},\ }\href {https://doi.org/10.1038/s41467-025-67958-0} {\bibfield  {journal} {\bibinfo  {journal} {Nature Communications}\ }\textbf {\bibinfo {volume} {17}},\ \bibinfo {pages} {1189} (\bibinfo {year} {2026})}\BibitemShut {NoStop}%
\bibitem [{\citenamefont {Whitelam}(2026{\natexlab{a}})}]{Whitelam2026GenerativeThermodynamic}%
  \BibitemOpen
  \bibfield  {author} {\bibinfo {author} {\bibfnamefont {S.}~\bibnamefont {Whitelam}},\ }\bibfield  {title} {\bibinfo {title} {Generative thermodynamic computing},\ }\href {https://doi.org/10.1103/kwyy-1xln} {\bibfield  {journal} {\bibinfo  {journal} {Physical Review Letters}\ }\textbf {\bibinfo {volume} {136}},\ \bibinfo {pages} {037101} (\bibinfo {year} {2026}{\natexlab{a}})}\BibitemShut {NoStop}%
\bibitem [{\citenamefont {Whitelam}(2026{\natexlab{b}})}]{Whitelam2026TrainingThermodynamic}%
  \BibitemOpen
  \bibfield  {author} {\bibinfo {author} {\bibfnamefont {S.}~\bibnamefont {Whitelam}},\ }\bibfield  {title} {\bibinfo {title} {Training thermodynamic computers by gradient descent},\ }\href {https://doi.org/10.1073/pnas.2528413123} {\bibfield  {journal} {\bibinfo  {journal} {Proceedings of the National Academy of Sciences of the United States of America}\ }\textbf {\bibinfo {volume} {123}},\ \bibinfo {pages} {e2528413123} (\bibinfo {year} {2026}{\natexlab{b}})}\BibitemShut {NoStop}%
\bibitem [{\citenamefont {Rumelhart}\ \emph {et~al.}(1986)\citenamefont {Rumelhart}, \citenamefont {Hinton},\ and\ \citenamefont {Williams}}]{RumelhartHintonWilliams1986Backprop}%
  \BibitemOpen
  \bibfield  {author} {\bibinfo {author} {\bibfnamefont {D.~E.}\ \bibnamefont {Rumelhart}}, \bibinfo {author} {\bibfnamefont {G.~E.}\ \bibnamefont {Hinton}},\ and\ \bibinfo {author} {\bibfnamefont {R.~J.}\ \bibnamefont {Williams}},\ }\bibfield  {title} {\bibinfo {title} {Learning representations by back-propagating errors},\ }\href {https://doi.org/10.1038/323533a0} {\bibfield  {journal} {\bibinfo  {journal} {Nature}\ }\textbf {\bibinfo {volume} {323}},\ \bibinfo {pages} {533} (\bibinfo {year} {1986})}\BibitemShut {NoStop}%
\bibitem [{\citenamefont {Werbos}(1990)}]{Werbos1990BPTT}%
  \BibitemOpen
  \bibfield  {author} {\bibinfo {author} {\bibfnamefont {P.~J.}\ \bibnamefont {Werbos}},\ }\bibfield  {title} {\bibinfo {title} {Backpropagation through time: what it does and how to do it},\ }\href {https://doi.org/10.1109/5.58337} {\bibfield  {journal} {\bibinfo  {journal} {Proceedings of the IEEE}\ }\textbf {\bibinfo {volume} {78}},\ \bibinfo {pages} {1550} (\bibinfo {year} {1990})}\BibitemShut {NoStop}%
\bibitem [{\citenamefont {Glasserman}(1991)}]{Glasserman1991GradientEstimation}%
  \BibitemOpen
  \bibfield  {author} {\bibinfo {author} {\bibfnamefont {P.}~\bibnamefont {Glasserman}},\ }\href@noop {} {\emph {\bibinfo {title} {Gradient Estimation Via Perturbation Analysis}}}\ (\bibinfo  {publisher} {Kluwer Academic Publishers},\ \bibinfo {address} {Boston},\ \bibinfo {year} {1991})\BibitemShut {NoStop}%
\bibitem [{\citenamefont {Schulman}\ \emph {et~al.}(2015)\citenamefont {Schulman}, \citenamefont {Heess}, \citenamefont {Weber},\ and\ \citenamefont {Abbeel}}]{Schulman2015StochasticComputationGraphs}%
  \BibitemOpen
  \bibfield  {author} {\bibinfo {author} {\bibfnamefont {J.}~\bibnamefont {Schulman}}, \bibinfo {author} {\bibfnamefont {N.}~\bibnamefont {Heess}}, \bibinfo {author} {\bibfnamefont {T.}~\bibnamefont {Weber}},\ and\ \bibinfo {author} {\bibfnamefont {P.}~\bibnamefont {Abbeel}},\ }\bibfield  {title} {\bibinfo {title} {Gradient estimation using stochastic computation graphs},\ }in\ \href {https://proceedings.neurips.cc/paper/2015/hash/de03beffeed9da5f3639a621bcab5dd4-Abstract.html} {\emph {\bibinfo {booktitle} {Advances in Neural Information Processing Systems}}},\ Vol.~\bibinfo {volume} {28}\ (\bibinfo {year} {2015})\ pp.\ \bibinfo {pages} {3528--3536}\BibitemShut {NoStop}%
\bibitem [{\citenamefont {Li}\ \emph {et~al.}(2020)\citenamefont {Li}, \citenamefont {Wong}, \citenamefont {Chen},\ and\ \citenamefont {Duvenaud}}]{Li2020ScalableSDEGradients}%
  \BibitemOpen
  \bibfield  {author} {\bibinfo {author} {\bibfnamefont {X.}~\bibnamefont {Li}}, \bibinfo {author} {\bibfnamefont {T.-K.~L.}\ \bibnamefont {Wong}}, \bibinfo {author} {\bibfnamefont {R.~T.~Q.}\ \bibnamefont {Chen}},\ and\ \bibinfo {author} {\bibfnamefont {D.}~\bibnamefont {Duvenaud}},\ }\bibfield  {title} {\bibinfo {title} {Scalable gradients for stochastic differential equations},\ }in\ \href {https://proceedings.mlr.press/v108/li20i.html} {\emph {\bibinfo {booktitle} {Proceedings of the Twenty Third International Conference on Artificial Intelligence and Statistics}}},\ \bibinfo {series} {Proceedings of Machine Learning Research}, Vol.\ \bibinfo {volume} {108}\ (\bibinfo  {publisher} {PMLR},\ \bibinfo {year} {2020})\ pp.\ \bibinfo {pages} {3870--3882}\BibitemShut {NoStop}%
\bibitem [{\citenamefont {LeCun}\ \emph {et~al.}(1998{\natexlab{a}})\citenamefont {LeCun}, \citenamefont {Bottou}, \citenamefont {Bengio},\ and\ \citenamefont {Haffner}}]{LeCun1998GradientBasedLearning}%
  \BibitemOpen
  \bibfield  {author} {\bibinfo {author} {\bibfnamefont {Y.}~\bibnamefont {LeCun}}, \bibinfo {author} {\bibfnamefont {L.}~\bibnamefont {Bottou}}, \bibinfo {author} {\bibfnamefont {Y.}~\bibnamefont {Bengio}},\ and\ \bibinfo {author} {\bibfnamefont {P.}~\bibnamefont {Haffner}},\ }\bibfield  {title} {\bibinfo {title} {Gradient-based learning applied to document recognition},\ }\href {https://doi.org/10.1109/5.726791} {\bibfield  {journal} {\bibinfo  {journal} {Proceedings of the IEEE}\ }\textbf {\bibinfo {volume} {86}},\ \bibinfo {pages} {2278} (\bibinfo {year} {1998}{\natexlab{a}})}\BibitemShut {NoStop}%
\bibitem [{\citenamefont {LeCun}\ \emph {et~al.}(1998{\natexlab{b}})\citenamefont {LeCun}, \citenamefont {Cortes},\ and\ \citenamefont {Burges}}]{LeCunMNIST}%
  \BibitemOpen
  \bibfield  {author} {\bibinfo {author} {\bibfnamefont {Y.}~\bibnamefont {LeCun}}, \bibinfo {author} {\bibfnamefont {C.}~\bibnamefont {Cortes}},\ and\ \bibinfo {author} {\bibfnamefont {C.~J.~C.}\ \bibnamefont {Burges}},\ }\href {https://doi.org/10.24432/C53K8Q} {\bibinfo {title} {The {MNIST} database of handwritten digits}} (\bibinfo {year} {1998}{\natexlab{b}})\BibitemShut {NoStop}%
\bibitem [{\citenamefont {Scellier}\ and\ \citenamefont {Bengio}(2017)}]{ScellierBengio2017EquilibriumPropagation}%
  \BibitemOpen
  \bibfield  {author} {\bibinfo {author} {\bibfnamefont {B.}~\bibnamefont {Scellier}}\ and\ \bibinfo {author} {\bibfnamefont {Y.}~\bibnamefont {Bengio}},\ }\bibfield  {title} {\bibinfo {title} {Equilibrium propagation: Bridging the gap between energy-based models and backpropagation},\ }\href {https://doi.org/10.3389/fncom.2017.00024} {\bibfield  {journal} {\bibinfo  {journal} {Frontiers in Computational Neuroscience}\ }\textbf {\bibinfo {volume} {11}},\ \bibinfo {pages} {24} (\bibinfo {year} {2017})}\BibitemShut {NoStop}%
\bibitem [{\citenamefont {Wright}\ \emph {et~al.}(2022)\citenamefont {Wright}, \citenamefont {Onodera}, \citenamefont {Stein}, \citenamefont {Wang}, \citenamefont {Schachter}, \citenamefont {Hu},\ and\ \citenamefont {McMahon}}]{Wright2022DeepPhysical}%
  \BibitemOpen
  \bibfield  {author} {\bibinfo {author} {\bibfnamefont {L.~G.}\ \bibnamefont {Wright}}, \bibinfo {author} {\bibfnamefont {T.}~\bibnamefont {Onodera}}, \bibinfo {author} {\bibfnamefont {M.~M.}\ \bibnamefont {Stein}}, \bibinfo {author} {\bibfnamefont {T.}~\bibnamefont {Wang}}, \bibinfo {author} {\bibfnamefont {D.~T.}\ \bibnamefont {Schachter}}, \bibinfo {author} {\bibfnamefont {Z.}~\bibnamefont {Hu}},\ and\ \bibinfo {author} {\bibfnamefont {P.~L.}\ \bibnamefont {McMahon}},\ }\bibfield  {title} {\bibinfo {title} {Deep physical neural networks trained with backpropagation},\ }\href {https://doi.org/10.1038/s41586-021-04223-6} {\bibfield  {journal} {\bibinfo  {journal} {Nature}\ }\textbf {\bibinfo {volume} {601}},\ \bibinfo {pages} {549} (\bibinfo {year} {2022})}\BibitemShut {NoStop}%
\bibitem [{\citenamefont {Manneschi}\ \emph {et~al.}(2025)\citenamefont {Manneschi}, \citenamefont {Vidamour}, \citenamefont {Stenning}, \citenamefont {Swindells}, \citenamefont {Venkat}, \citenamefont {Griffin}, \citenamefont {Gui}, \citenamefont {Sonawala}, \citenamefont {Donskikh}, \citenamefont {Hariga}, \citenamefont {Donati}, \citenamefont {Stepney}, \citenamefont {Branford}, \citenamefont {Gartside}, \citenamefont {Hayward}, \citenamefont {Ellis},\ and\ \citenamefont {Vasilaki}}]{Manneschi2025NoiseAware}%
  \BibitemOpen
  \bibfield  {author} {\bibinfo {author} {\bibfnamefont {L.}~\bibnamefont {Manneschi}}, \bibinfo {author} {\bibfnamefont {I.~T.}\ \bibnamefont {Vidamour}}, \bibinfo {author} {\bibfnamefont {K.~D.}\ \bibnamefont {Stenning}}, \bibinfo {author} {\bibfnamefont {C.}~\bibnamefont {Swindells}}, \bibinfo {author} {\bibfnamefont {G.}~\bibnamefont {Venkat}}, \bibinfo {author} {\bibfnamefont {D.}~\bibnamefont {Griffin}}, \bibinfo {author} {\bibfnamefont {L.}~\bibnamefont {Gui}}, \bibinfo {author} {\bibfnamefont {D.}~\bibnamefont {Sonawala}}, \bibinfo {author} {\bibfnamefont {D.}~\bibnamefont {Donskikh}}, \bibinfo {author} {\bibfnamefont {D.}~\bibnamefont {Hariga}}, \bibinfo {author} {\bibfnamefont {E.}~\bibnamefont {Donati}}, \bibinfo {author} {\bibfnamefont {S.}~\bibnamefont {Stepney}}, \bibinfo {author} {\bibfnamefont {W.~R.}\ \bibnamefont {Branford}}, \bibinfo {author} {\bibfnamefont {J.~C.}\ \bibnamefont {Gartside}}, \bibinfo {author} {\bibfnamefont {T.~J.}\ \bibnamefont {Hayward}}, \bibinfo {author} {\bibfnamefont {M.~O.~A.}\ \bibnamefont {Ellis}},\ and\ \bibinfo {author} {\bibfnamefont {E.}~\bibnamefont {Vasilaki}},\ }\bibfield  {title} {\bibinfo {title} {Noise-aware training of neuromorphic dynamic device networks},\ }\href {https://doi.org/10.1038/s41467-025-64232-1} {\bibfield  {journal} {\bibinfo  {journal} {Nature Communications}\ }\textbf {\bibinfo {volume} {16}},\ \bibinfo {pages} {9192} (\bibinfo {year} {2025})}\BibitemShut {NoStop}%
\bibitem [{\citenamefont {Chatterjee}(2009)}]{Chatterjee2009Poincare}%
  \BibitemOpen
  \bibfield  {author} {\bibinfo {author} {\bibfnamefont {S.}~\bibnamefont {Chatterjee}},\ }\bibfield  {title} {\bibinfo {title} {Fluctuations of eigenvalues and second order {Poincar\'e} inequalities},\ }\href {https://doi.org/10.1007/s00440-007-0118-6} {\bibfield  {journal} {\bibinfo  {journal} {Probability Theory and Related Fields}\ }\textbf {\bibinfo {volume} {143}},\ \bibinfo {pages} {1} (\bibinfo {year} {2009})}\BibitemShut {NoStop}%
\bibitem [{\citenamefont {Sekimoto}(2010)}]{Sekimoto2010StochasticEnergetics}%
  \BibitemOpen
  \bibfield  {author} {\bibinfo {author} {\bibfnamefont {K.}~\bibnamefont {Sekimoto}},\ }\href {https://doi.org/10.1007/978-3-642-05411-2} {\emph {\bibinfo {title} {Stochastic Energetics}}},\ \bibinfo {series} {Lecture Notes in Physics}, Vol.\ \bibinfo {volume} {799}\ (\bibinfo  {publisher} {Springer},\ \bibinfo {year} {2010})\BibitemShut {NoStop}%
\bibitem [{\citenamefont {Seifert}(2012)}]{Seifert2012StochasticThermodynamics}%
  \BibitemOpen
  \bibfield  {author} {\bibinfo {author} {\bibfnamefont {U.}~\bibnamefont {Seifert}},\ }\bibfield  {title} {\bibinfo {title} {Stochastic thermodynamics, fluctuation theorems and molecular machines},\ }\href {https://doi.org/10.1088/0034-4885/75/12/126001} {\bibfield  {journal} {\bibinfo  {journal} {Reports on Progress in Physics}\ }\textbf {\bibinfo {volume} {75}},\ \bibinfo {pages} {126001} (\bibinfo {year} {2012})}\BibitemShut {NoStop}%
\bibitem [{\citenamefont {Wang}\ and\ \citenamefont {Deng}(2026{\natexlab{a}})}]{WangDeng2026OnlineLocal}%
  \BibitemOpen
  \bibfield  {author} {\bibinfo {author} {\bibfnamefont {H.}~\bibnamefont {Wang}}\ and\ \bibinfo {author} {\bibfnamefont {W.}~\bibnamefont {Deng}},\ }\href {https://doi.org/10.48550/arXiv.2609.15439} {\bibinfo {title} {Online local learning for generative thermodynamic computing}} (\bibinfo {year} {2026}{\natexlab{a}}),\ \bibinfo {note} {preprint},\ \Eprint {https://arxiv.org/abs/2609.15439} {arXiv:2609.15439 [physics.data-an]} \BibitemShut {NoStop}%
\bibitem [{\citenamefont {Sajnok}\ and\ \citenamefont {Matuszewski}(2026)}]{SajnokMatuszewski2026NEP}%
  \BibitemOpen
  \bibfield  {author} {\bibinfo {author} {\bibfnamefont {K.}~\bibnamefont {Sajnok}}\ and\ \bibinfo {author} {\bibfnamefont {M.}~\bibnamefont {Matuszewski}},\ }\bibfield  {title} {\bibinfo {title} {Near-equilibrium propagation training in nonlinear wave systems},\ }\href {https://doi.org/10.1103/qd75-znrn} {\bibfield  {journal} {\bibinfo  {journal} {PRX Intelligence}\ }\textbf {\bibinfo {volume} {1}},\ \bibinfo {pages} {013022} (\bibinfo {year} {2026})}\BibitemShut {NoStop}%
\bibitem [{\citenamefont {Hermans}\ \emph {et~al.}(2015)\citenamefont {Hermans}, \citenamefont {Burm}, \citenamefont {Van~Vaerenbergh}, \citenamefont {Dambre},\ and\ \citenamefont {Bienstman}}]{Hermans2015TrainableHardware}%
  \BibitemOpen
  \bibfield  {author} {\bibinfo {author} {\bibfnamefont {M.}~\bibnamefont {Hermans}}, \bibinfo {author} {\bibfnamefont {M.}~\bibnamefont {Burm}}, \bibinfo {author} {\bibfnamefont {T.}~\bibnamefont {Van~Vaerenbergh}}, \bibinfo {author} {\bibfnamefont {J.}~\bibnamefont {Dambre}},\ and\ \bibinfo {author} {\bibfnamefont {P.}~\bibnamefont {Bienstman}},\ }\bibfield  {title} {\bibinfo {title} {Trainable hardware for dynamical computing using error backpropagation through physical media},\ }\href {https://doi.org/10.1038/ncomms7729} {\bibfield  {journal} {\bibinfo  {journal} {Nature Communications}\ }\textbf {\bibinfo {volume} {6}},\ \bibinfo {pages} {6729} (\bibinfo {year} {2015})}\BibitemShut {NoStop}%
\bibitem [{\citenamefont {L{\'o}pez-Pastor}\ and\ \citenamefont {Marquardt}(2023)}]{LopezPastorMarquardt2023HamiltonianEcho}%
  \BibitemOpen
  \bibfield  {author} {\bibinfo {author} {\bibfnamefont {V.}~\bibnamefont {L{\'o}pez-Pastor}}\ and\ \bibinfo {author} {\bibfnamefont {F.}~\bibnamefont {Marquardt}},\ }\bibfield  {title} {\bibinfo {title} {Self-learning machines based on {Hamiltonian} echo backpropagation},\ }\href {https://doi.org/10.1103/PhysRevX.13.031020} {\bibfield  {journal} {\bibinfo  {journal} {Physical Review X}\ }\textbf {\bibinfo {volume} {13}},\ \bibinfo {pages} {031020} (\bibinfo {year} {2023})}\BibitemShut {NoStop}%
\bibitem [{\citenamefont {Engel}\ \emph {et~al.}(2023)\citenamefont {Engel}, \citenamefont {Smith},\ and\ \citenamefont {Brenner}}]{Engel2023OptimalControl}%
  \BibitemOpen
  \bibfield  {author} {\bibinfo {author} {\bibfnamefont {M.~C.}\ \bibnamefont {Engel}}, \bibinfo {author} {\bibfnamefont {J.~A.}\ \bibnamefont {Smith}},\ and\ \bibinfo {author} {\bibfnamefont {M.~P.}\ \bibnamefont {Brenner}},\ }\bibfield  {title} {\bibinfo {title} {Optimal control of nonequilibrium systems through automatic differentiation},\ }\href {https://doi.org/10.1103/PhysRevX.13.041032} {\bibfield  {journal} {\bibinfo  {journal} {Physical Review X}\ }\textbf {\bibinfo {volume} {13}},\ \bibinfo {pages} {041032} (\bibinfo {year} {2023})}\BibitemShut {NoStop}%
\bibitem [{\citenamefont {Lyu}\ \emph {et~al.}(2026)\citenamefont {Lyu}, \citenamefont {Ray},\ and\ \citenamefont {Crutchfield}}]{LyuRayCrutchfield2026OptimalComputation}%
  \BibitemOpen
  \bibfield  {author} {\bibinfo {author} {\bibfnamefont {J.}~\bibnamefont {Lyu}}, \bibinfo {author} {\bibfnamefont {K.~J.}\ \bibnamefont {Ray}},\ and\ \bibinfo {author} {\bibfnamefont {J.~P.}\ \bibnamefont {Crutchfield}},\ }\bibfield  {title} {\bibinfo {title} {Optimal computation from fluctuation responses},\ }\href {https://doi.org/10.1103/8xjg-rbdm} {\bibfield  {journal} {\bibinfo  {journal} {Physical Review Research}\ }\textbf {\bibinfo {volume} {8}},\ \bibinfo {pages} {023253} (\bibinfo {year} {2026})}\BibitemShut {NoStop}%
\bibitem [{\citenamefont {Stern}\ and\ \citenamefont {Murugan}(2023)}]{SternMurugan2023PhysicalLearning}%
  \BibitemOpen
  \bibfield  {author} {\bibinfo {author} {\bibfnamefont {M.}~\bibnamefont {Stern}}\ and\ \bibinfo {author} {\bibfnamefont {A.}~\bibnamefont {Murugan}},\ }\bibfield  {title} {\bibinfo {title} {Learning without neurons in physical systems},\ }\href {https://doi.org/10.1146/annurev-conmatphys-040821-113439} {\bibfield  {journal} {\bibinfo  {journal} {Annual Review of Condensed Matter Physics}\ }\textbf {\bibinfo {volume} {14}},\ \bibinfo {pages} {417} (\bibinfo {year} {2023})}\BibitemShut {NoStop}%
\bibitem [{\citenamefont {Stern}\ \emph {et~al.}(2025)\citenamefont {Stern}, \citenamefont {Guzman}, \citenamefont {Martins}, \citenamefont {Liu},\ and\ \citenamefont {Balasubramanian}}]{Stern2025PhysicalNetworks}%
  \BibitemOpen
  \bibfield  {author} {\bibinfo {author} {\bibfnamefont {M.}~\bibnamefont {Stern}}, \bibinfo {author} {\bibfnamefont {M.}~\bibnamefont {Guzman}}, \bibinfo {author} {\bibfnamefont {F.}~\bibnamefont {Martins}}, \bibinfo {author} {\bibfnamefont {A.~J.}\ \bibnamefont {Liu}},\ and\ \bibinfo {author} {\bibfnamefont {V.}~\bibnamefont {Balasubramanian}},\ }\bibfield  {title} {\bibinfo {title} {Physical networks become what they learn},\ }\href {https://doi.org/10.1103/PhysRevLett.134.147402} {\bibfield  {journal} {\bibinfo  {journal} {Physical Review Letters}\ }\textbf {\bibinfo {volume} {134}},\ \bibinfo {pages} {147402} (\bibinfo {year} {2025})}\BibitemShut {NoStop}%
\bibitem [{\citenamefont {Lim}\ \emph {et~al.}(2021)\citenamefont {Lim}, \citenamefont {Erichson}, \citenamefont {Hodgkinson},\ and\ \citenamefont {Mahoney}}]{Lim2021NoisyRNN}%
  \BibitemOpen
  \bibfield  {author} {\bibinfo {author} {\bibfnamefont {S.~H.}\ \bibnamefont {Lim}}, \bibinfo {author} {\bibfnamefont {N.~B.}\ \bibnamefont {Erichson}}, \bibinfo {author} {\bibfnamefont {L.}~\bibnamefont {Hodgkinson}},\ and\ \bibinfo {author} {\bibfnamefont {M.~W.}\ \bibnamefont {Mahoney}},\ }\bibfield  {title} {\bibinfo {title} {Noisy recurrent neural networks},\ }in\ \href {https://proceedings.neurips.cc/paper_files/paper/2021/hash/29301521774ff3cbd26652b2d5c95996-Abstract.html} {\emph {\bibinfo {booktitle} {Advances in Neural Information Processing Systems}}},\ Vol.~\bibinfo {volume} {34}\ (\bibinfo {year} {2021})\ pp.\ \bibinfo {pages} {5124--5137}\BibitemShut {NoStop}%
\bibitem [{\citenamefont {Lockwood}\ \emph {et~al.}(2026)\citenamefont {Lockwood}, \citenamefont {B{\'e}janin}, \citenamefont {Bus}, \citenamefont {Chamberland}, \citenamefont {Huembeli}, \citenamefont {Sch{\"a}fer},\ and\ \citenamefont {Verdon}}]{Lockwood2026Blueprint}%
  \BibitemOpen
  \bibfield  {author} {\bibinfo {author} {\bibfnamefont {O.}~\bibnamefont {Lockwood}}, \bibinfo {author} {\bibfnamefont {J.}~\bibnamefont {B{\'e}janin}}, \bibinfo {author} {\bibfnamefont {J.}~\bibnamefont {Bus}}, \bibinfo {author} {\bibfnamefont {C.}~\bibnamefont {Chamberland}}, \bibinfo {author} {\bibfnamefont {P.}~\bibnamefont {Huembeli}}, \bibinfo {author} {\bibfnamefont {F.}~\bibnamefont {Sch{\"a}fer}},\ and\ \bibinfo {author} {\bibfnamefont {G.}~\bibnamefont {Verdon}},\ }\href {https://doi.org/10.48550/arXiv.2607.16183} {\bibinfo {title} {A blueprint for equilibrium-based differentiable continuous-variable thermodynamic computing}} (\bibinfo {year} {2026}),\ \bibinfo {note} {preprint},\ \Eprint {https://arxiv.org/abs/2607.16183} {arXiv:2607.16183 [cs.LG]} \BibitemShut {NoStop}%
\bibitem [{\citenamefont {Moore}(2026)}]{Moore2026ScalingThermodynamicAI}%
  \BibitemOpen
  \bibfield  {author} {\bibinfo {author} {\bibfnamefont {A.~G.}\ \bibnamefont {Moore}},\ }\href {https://doi.org/10.48550/arXiv.2607.00170} {\bibinfo {title} {Scaling up thermodynamic {AI} models}} (\bibinfo {year} {2026}),\ \bibinfo {note} {preprint},\ \Eprint {https://arxiv.org/abs/2607.00170} {arXiv:2607.00170 [cs.LG]} \BibitemShut {NoStop}%
\bibitem [{\citenamefont {Wang}\ and\ \citenamefont {Achour}(2026)}]{WangAchour2026AnalogDynamics}%
  \BibitemOpen
  \bibfield  {author} {\bibinfo {author} {\bibfnamefont {Y.-N.}\ \bibnamefont {Wang}}\ and\ \bibinfo {author} {\bibfnamefont {S.}~\bibnamefont {Achour}},\ }\href {https://doi.org/10.48550/arXiv.2606.27294} {\bibinfo {title} {Generative models on analog hardware with dynamics}} (\bibinfo {year} {2026}),\ \bibinfo {note} {preprint},\ \Eprint {https://arxiv.org/abs/2606.27294} {arXiv:2606.27294 [cs.ET]} \BibitemShut {NoStop}%
\bibitem [{Sup()}]{SupplementalMaterial}%
  \BibitemOpen
  \href@noop {} {}\bibinfo {note} {See the Supplemental Material appended to this preprint for the model and gradient checks, response to thermal fluctuations, training and evaluation protocols, detailed results and frozen-model diagnostics, and inference-core energy accounting (Secs.~S1--S5), including Refs.~\cite{Mohamed2020MonteCarloGradients,WarrenAllen2012Malliavin,KlingerRotskoff2025ScoreShifted,AckleyHintonSejnowski1985BoltzmannMachine,Hutzenthaler2011EulerDivergence,LoshchilovHutter2019AdamW,Giles2008Multilevel}}\BibitemShut {NoStop}%
\bibitem [{\citenamefont {Wang}\ and\ \citenamefont {Deng}(2026{\natexlab{b}})}]{WangDeng2026FigureData}%
  \BibitemOpen
  \bibfield  {author} {\bibinfo {author} {\bibfnamefont {H.}~\bibnamefont {Wang}}\ and\ \bibinfo {author} {\bibfnamefont {W.}~\bibnamefont {Deng}},\ }\href {https://github.com/wanghuilin8/thermodynamic-backpropagation/tree/71059a99fc0297d0cc1c2ffa86fca7615b0dcc66/thermodynamic-backpropagation} {\bibinfo {title} {Figure data and plotting code for ``{Training} thermodynamic computers by backpropagation''}} (\bibinfo {year} {2026}{\natexlab{b}}),\ \bibinfo {note} {{GitHub}, \mbox{commit \texttt{71059a9}}, \mbox{\href{https://github.com/wanghuilin8/thermodynamic-backpropagation}{wanghuilin8/thermodynamic-backpropagation}}}\BibitemShut {NoStop}%
\bibitem [{\citenamefont {Mohamed}\ \emph {et~al.}(2020)\citenamefont {Mohamed}, \citenamefont {Rosca}, \citenamefont {Figurnov},\ and\ \citenamefont {Mnih}}]{Mohamed2020MonteCarloGradients}%
  \BibitemOpen
  \bibfield  {author} {\bibinfo {author} {\bibfnamefont {S.}~\bibnamefont {Mohamed}}, \bibinfo {author} {\bibfnamefont {M.}~\bibnamefont {Rosca}}, \bibinfo {author} {\bibfnamefont {M.}~\bibnamefont {Figurnov}},\ and\ \bibinfo {author} {\bibfnamefont {A.}~\bibnamefont {Mnih}},\ }\bibfield  {title} {\bibinfo {title} {{Monte Carlo} gradient estimation in machine learning},\ }\href {https://jmlr.org/papers/v21/19-346.html} {\bibfield  {journal} {\bibinfo  {journal} {Journal of Machine Learning Research}\ }\textbf {\bibinfo {volume} {21}},\ \bibinfo {pages} {1} (\bibinfo {year} {2020})}\BibitemShut {NoStop}%
\bibitem [{\citenamefont {Warren}\ and\ \citenamefont {Allen}(2012)}]{WarrenAllen2012Malliavin}%
  \BibitemOpen
  \bibfield  {author} {\bibinfo {author} {\bibfnamefont {P.~B.}\ \bibnamefont {Warren}}\ and\ \bibinfo {author} {\bibfnamefont {R.~J.}\ \bibnamefont {Allen}},\ }\bibfield  {title} {\bibinfo {title} {{Malliavin} weight sampling for computing sensitivity coefficients in {Brownian} dynamics simulations},\ }\href {https://doi.org/10.1103/PhysRevLett.109.250601} {\bibfield  {journal} {\bibinfo  {journal} {Physical Review Letters}\ }\textbf {\bibinfo {volume} {109}},\ \bibinfo {pages} {250601} (\bibinfo {year} {2012})}\BibitemShut {NoStop}%
\bibitem [{\citenamefont {Klinger}\ and\ \citenamefont {Rotskoff}(2025)}]{KlingerRotskoff2025ScoreShifted}%
  \BibitemOpen
  \bibfield  {author} {\bibinfo {author} {\bibfnamefont {J.}~\bibnamefont {Klinger}}\ and\ \bibinfo {author} {\bibfnamefont {G.~M.}\ \bibnamefont {Rotskoff}},\ }\bibfield  {title} {\bibinfo {title} {Computing nonequilibrium responses with score-shifted stochastic differential equations},\ }\href {https://doi.org/10.1103/PhysRevLett.134.097101} {\bibfield  {journal} {\bibinfo  {journal} {Physical Review Letters}\ }\textbf {\bibinfo {volume} {134}},\ \bibinfo {pages} {097101} (\bibinfo {year} {2025})}\BibitemShut {NoStop}%
\bibitem [{\citenamefont {Ackley}\ \emph {et~al.}(1985)\citenamefont {Ackley}, \citenamefont {Hinton},\ and\ \citenamefont {Sejnowski}}]{AckleyHintonSejnowski1985BoltzmannMachine}%
  \BibitemOpen
  \bibfield  {author} {\bibinfo {author} {\bibfnamefont {D.~H.}\ \bibnamefont {Ackley}}, \bibinfo {author} {\bibfnamefont {G.~E.}\ \bibnamefont {Hinton}},\ and\ \bibinfo {author} {\bibfnamefont {T.~J.}\ \bibnamefont {Sejnowski}},\ }\bibfield  {title} {\bibinfo {title} {A learning algorithm for {Boltzmann} machines},\ }\href {https://doi.org/10.1207/s15516709cog0901_7} {\bibfield  {journal} {\bibinfo  {journal} {Cognitive Science}\ }\textbf {\bibinfo {volume} {9}},\ \bibinfo {pages} {147} (\bibinfo {year} {1985})}\BibitemShut {NoStop}%
\bibitem [{\citenamefont {Hutzenthaler}\ \emph {et~al.}(2011)\citenamefont {Hutzenthaler}, \citenamefont {Jentzen},\ and\ \citenamefont {Kloeden}}]{Hutzenthaler2011EulerDivergence}%
  \BibitemOpen
  \bibfield  {author} {\bibinfo {author} {\bibfnamefont {M.}~\bibnamefont {Hutzenthaler}}, \bibinfo {author} {\bibfnamefont {A.}~\bibnamefont {Jentzen}},\ and\ \bibinfo {author} {\bibfnamefont {P.~E.}\ \bibnamefont {Kloeden}},\ }\bibfield  {title} {\bibinfo {title} {Strong and weak divergence in finite time of {Euler}'s method for stochastic differential equations with non-globally {Lipschitz} continuous coefficients},\ }\href {https://doi.org/10.1098/rspa.2010.0348} {\bibfield  {journal} {\bibinfo  {journal} {Proceedings of the Royal Society A: Mathematical, Physical and Engineering Sciences}\ }\textbf {\bibinfo {volume} {467}},\ \bibinfo {pages} {1563} (\bibinfo {year} {2011})}\BibitemShut {NoStop}%
\bibitem [{\citenamefont {Loshchilov}\ and\ \citenamefont {Hutter}(2019)}]{LoshchilovHutter2019AdamW}%
  \BibitemOpen
  \bibfield  {author} {\bibinfo {author} {\bibfnamefont {I.}~\bibnamefont {Loshchilov}}\ and\ \bibinfo {author} {\bibfnamefont {F.}~\bibnamefont {Hutter}},\ }\bibfield  {title} {\bibinfo {title} {Decoupled weight decay regularization},\ }in\ \href {https://openreview.net/forum?id=Bkg6RiCqY7} {\emph {\bibinfo {booktitle} {International Conference on Learning Representations}}}\ (\bibinfo {year} {2019})\BibitemShut {NoStop}%
\bibitem [{\citenamefont {Giles}(2008)}]{Giles2008Multilevel}%
  \BibitemOpen
  \bibfield  {author} {\bibinfo {author} {\bibfnamefont {M.~B.}\ \bibnamefont {Giles}},\ }\bibfield  {title} {\bibinfo {title} {Multilevel {Monte Carlo} path simulation},\ }\href {https://doi.org/10.1287/opre.1070.0496} {\bibfield  {journal} {\bibinfo  {journal} {Operations Research}\ }\textbf {\bibinfo {volume} {56}},\ \bibinfo {pages} {607} (\bibinfo {year} {2008})}\BibitemShut {NoStop}%
\end{thebibliography}%


\begin{thebibliography}{12}%
\makeatletter
\providecommand \@ifxundefined [1]{%
 \@ifx{#1\undefined}
}%
\providecommand \@ifnum [1]{%
 \ifnum #1\expandafter \@firstoftwo
 \else \expandafter \@secondoftwo
 \fi
}%
\providecommand \@ifx [1]{%
 \ifx #1\expandafter \@firstoftwo
 \else \expandafter \@secondoftwo
 \fi
}%
\providecommand \natexlab [1]{#1}%
\providecommand \enquote  [1]{``#1''}%
\providecommand \bibnamefont  [1]{#1}%
\providecommand \bibfnamefont [1]{#1}%
\providecommand \citenamefont [1]{#1}%
\providecommand \href@noop [0]{\@secondoftwo}%
\providecommand \href [0]{\begingroup \@sanitize@url \@href}%
\providecommand \@href[1]{\@@startlink{#1}\@@href}%
\providecommand \@@href[1]{\endgroup#1\@@endlink}%
\providecommand \@sanitize@url [0]{\catcode `\\12\catcode `\$12\catcode `\&12\catcode `\#12\catcode `\^12\catcode `\_12\catcode `\%12\relax}%
\providecommand \@@startlink[1]{}%
\providecommand \@@endlink[0]{}%
\providecommand \url  [0]{\begingroup\@sanitize@url \@url }%
\providecommand \@url [1]{\endgroup\@href {#1}{\urlprefix }}%
\providecommand \urlprefix  [0]{URL }%
\providecommand \Eprint [0]{\href }%
\providecommand \doibase [0]{https://doi.org/}%
\providecommand \selectlanguage [0]{\@gobble}%
\providecommand \bibinfo  [0]{\@secondoftwo}%
\providecommand \bibfield  [0]{\@secondoftwo}%
\providecommand \translation [1]{[#1]}%
\providecommand \BibitemOpen [0]{}%
\providecommand \bibitemStop [0]{}%
\providecommand \bibitemNoStop [0]{.\EOS\space}%
\providecommand \EOS [0]{\spacefactor3000\relax}%
\providecommand \BibitemShut  [1]{\csname bibitem#1\endcsname}%
\let\auto@bib@innerbib\@empty
\bibitem [{\citenamefont {Mohamed}\ \emph {et~al.}(2020)\citenamefont {Mohamed}, \citenamefont {Rosca}, \citenamefont {Figurnov},\ and\ \citenamefont {Mnih}}]{Mohamed2020MonteCarloGradients}%
  \BibitemOpen
  \bibfield  {author} {\bibinfo {author} {\bibfnamefont {S.}~\bibnamefont {Mohamed}}, \bibinfo {author} {\bibfnamefont {M.}~\bibnamefont {Rosca}}, \bibinfo {author} {\bibfnamefont {M.}~\bibnamefont {Figurnov}},\ and\ \bibinfo {author} {\bibfnamefont {A.}~\bibnamefont {Mnih}},\ }\bibfield  {title} {\bibinfo {title} {{Monte Carlo} gradient estimation in machine learning},\ }\href {https://jmlr.org/papers/v21/19-346.html} {\bibfield  {journal} {\bibinfo  {journal} {Journal of Machine Learning Research}\ }\textbf {\bibinfo {volume} {21}},\ \bibinfo {pages} {1} (\bibinfo {year} {2020})}\BibitemShut {NoStop}%
\bibitem [{\citenamefont {Warren}\ and\ \citenamefont {Allen}(2012)}]{WarrenAllen2012Malliavin}%
  \BibitemOpen
  \bibfield  {author} {\bibinfo {author} {\bibfnamefont {P.~B.}\ \bibnamefont {Warren}}\ and\ \bibinfo {author} {\bibfnamefont {R.~J.}\ \bibnamefont {Allen}},\ }\bibfield  {title} {\bibinfo {title} {{Malliavin} weight sampling for computing sensitivity coefficients in {Brownian} dynamics simulations},\ }\href {https://doi.org/10.1103/PhysRevLett.109.250601} {\bibfield  {journal} {\bibinfo  {journal} {Physical Review Letters}\ }\textbf {\bibinfo {volume} {109}},\ \bibinfo {pages} {250601} (\bibinfo {year} {2012})}\BibitemShut {NoStop}%
\bibitem [{\citenamefont {Klinger}\ and\ \citenamefont {Rotskoff}(2025)}]{KlingerRotskoff2025ScoreShifted}%
  \BibitemOpen
  \bibfield  {author} {\bibinfo {author} {\bibfnamefont {J.}~\bibnamefont {Klinger}}\ and\ \bibinfo {author} {\bibfnamefont {G.~M.}\ \bibnamefont {Rotskoff}},\ }\bibfield  {title} {\bibinfo {title} {Computing nonequilibrium responses with score-shifted stochastic differential equations},\ }\href {https://doi.org/10.1103/PhysRevLett.134.097101} {\bibfield  {journal} {\bibinfo  {journal} {Physical Review Letters}\ }\textbf {\bibinfo {volume} {134}},\ \bibinfo {pages} {097101} (\bibinfo {year} {2025})}\BibitemShut {NoStop}%
\bibitem [{\citenamefont {Ackley}\ \emph {et~al.}(1985)\citenamefont {Ackley}, \citenamefont {Hinton},\ and\ \citenamefont {Sejnowski}}]{AckleyHintonSejnowski1985BoltzmannMachine}%
  \BibitemOpen
  \bibfield  {author} {\bibinfo {author} {\bibfnamefont {D.~H.}\ \bibnamefont {Ackley}}, \bibinfo {author} {\bibfnamefont {G.~E.}\ \bibnamefont {Hinton}},\ and\ \bibinfo {author} {\bibfnamefont {T.~J.}\ \bibnamefont {Sejnowski}},\ }\bibfield  {title} {\bibinfo {title} {A learning algorithm for {Boltzmann} machines},\ }\href {https://doi.org/10.1207/s15516709cog0901_7} {\bibfield  {journal} {\bibinfo  {journal} {Cognitive Science}\ }\textbf {\bibinfo {volume} {9}},\ \bibinfo {pages} {147} (\bibinfo {year} {1985})}\BibitemShut {NoStop}%
\bibitem [{\citenamefont {Scellier}\ and\ \citenamefont {Bengio}(2017)}]{ScellierBengio2017EquilibriumPropagation}%
  \BibitemOpen
  \bibfield  {author} {\bibinfo {author} {\bibfnamefont {B.}~\bibnamefont {Scellier}}\ and\ \bibinfo {author} {\bibfnamefont {Y.}~\bibnamefont {Bengio}},\ }\bibfield  {title} {\bibinfo {title} {Equilibrium propagation: Bridging the gap between energy-based models and backpropagation},\ }\href {https://doi.org/10.3389/fncom.2017.00024} {\bibfield  {journal} {\bibinfo  {journal} {Frontiers in Computational Neuroscience}\ }\textbf {\bibinfo {volume} {11}},\ \bibinfo {pages} {24} (\bibinfo {year} {2017})}\BibitemShut {NoStop}%
\bibitem [{\citenamefont {Chatterjee}(2009)}]{Chatterjee2009Poincare}%
  \BibitemOpen
  \bibfield  {author} {\bibinfo {author} {\bibfnamefont {S.}~\bibnamefont {Chatterjee}},\ }\bibfield  {title} {\bibinfo {title} {Fluctuations of eigenvalues and second order {Poincar\'e} inequalities},\ }\href {https://doi.org/10.1007/s00440-007-0118-6} {\bibfield  {journal} {\bibinfo  {journal} {Probability Theory and Related Fields}\ }\textbf {\bibinfo {volume} {143}},\ \bibinfo {pages} {1} (\bibinfo {year} {2009})}\BibitemShut {NoStop}%
\bibitem [{\citenamefont {Loshchilov}\ and\ \citenamefont {Hutter}(2019)}]{LoshchilovHutter2019AdamW}%
  \BibitemOpen
  \bibfield  {author} {\bibinfo {author} {\bibfnamefont {I.}~\bibnamefont {Loshchilov}}\ and\ \bibinfo {author} {\bibfnamefont {F.}~\bibnamefont {Hutter}},\ }\bibfield  {title} {\bibinfo {title} {Decoupled weight decay regularization},\ }in\ \href {https://openreview.net/forum?id=Bkg6RiCqY7} {\emph {\bibinfo {booktitle} {International Conference on Learning Representations}}}\ (\bibinfo {year} {2019})\BibitemShut {NoStop}%
\bibitem [{\citenamefont {Giles}(2008)}]{Giles2008Multilevel}%
  \BibitemOpen
  \bibfield  {author} {\bibinfo {author} {\bibfnamefont {M.~B.}\ \bibnamefont {Giles}},\ }\bibfield  {title} {\bibinfo {title} {Multilevel {Monte Carlo} path simulation},\ }\href {https://doi.org/10.1287/opre.1070.0496} {\bibfield  {journal} {\bibinfo  {journal} {Operations Research}\ }\textbf {\bibinfo {volume} {56}},\ \bibinfo {pages} {607} (\bibinfo {year} {2008})}\BibitemShut {NoStop}%
\bibitem [{\citenamefont {Hutzenthaler}\ \emph {et~al.}(2011)\citenamefont {Hutzenthaler}, \citenamefont {Jentzen},\ and\ \citenamefont {Kloeden}}]{Hutzenthaler2011EulerDivergence}%
  \BibitemOpen
  \bibfield  {author} {\bibinfo {author} {\bibfnamefont {M.}~\bibnamefont {Hutzenthaler}}, \bibinfo {author} {\bibfnamefont {A.}~\bibnamefont {Jentzen}},\ and\ \bibinfo {author} {\bibfnamefont {P.~E.}\ \bibnamefont {Kloeden}},\ }\bibfield  {title} {\bibinfo {title} {Strong and weak divergence in finite time of {Euler}'s method for stochastic differential equations with non-globally {Lipschitz} continuous coefficients},\ }\href {https://doi.org/10.1098/rspa.2010.0348} {\bibfield  {journal} {\bibinfo  {journal} {Proceedings of the Royal Society A: Mathematical, Physical and Engineering Sciences}\ }\textbf {\bibinfo {volume} {467}},\ \bibinfo {pages} {1563} (\bibinfo {year} {2011})}\BibitemShut {NoStop}%
\bibitem [{\citenamefont {Sekimoto}(2010)}]{Sekimoto2010StochasticEnergetics}%
  \BibitemOpen
  \bibfield  {author} {\bibinfo {author} {\bibfnamefont {K.}~\bibnamefont {Sekimoto}},\ }\href {https://doi.org/10.1007/978-3-642-05411-2} {\emph {\bibinfo {title} {Stochastic Energetics}}},\ \bibinfo {series} {Lecture Notes in Physics}, Vol.\ \bibinfo {volume} {799}\ (\bibinfo  {publisher} {Springer},\ \bibinfo {year} {2010})\BibitemShut {NoStop}%
\bibitem [{\citenamefont {Seifert}(2012)}]{Seifert2012StochasticThermodynamics}%
  \BibitemOpen
  \bibfield  {author} {\bibinfo {author} {\bibfnamefont {U.}~\bibnamefont {Seifert}},\ }\bibfield  {title} {\bibinfo {title} {Stochastic thermodynamics, fluctuation theorems and molecular machines},\ }\href {https://doi.org/10.1088/0034-4885/75/12/126001} {\bibfield  {journal} {\bibinfo  {journal} {Reports on Progress in Physics}\ }\textbf {\bibinfo {volume} {75}},\ \bibinfo {pages} {126001} (\bibinfo {year} {2012})}\BibitemShut {NoStop}%
\bibitem [{\citenamefont {Whitelam}(2026)}]{Whitelam2026TrainingThermodynamic}%
  \BibitemOpen
  \bibfield  {author} {\bibinfo {author} {\bibfnamefont {S.}~\bibnamefont {Whitelam}},\ }\bibfield  {title} {\bibinfo {title} {Training thermodynamic computers by gradient descent},\ }\href {https://doi.org/10.1073/pnas.2528413123} {\bibfield  {journal} {\bibinfo  {journal} {Proceedings of the National Academy of Sciences of the United States of America}\ }\textbf {\bibinfo {volume} {123}},\ \bibinfo {pages} {e2528413123} (\bibinfo {year} {2026})}\BibitemShut {NoStop}%
\end{thebibliography}%
\end{document}


\title{Supplemental Material: Training thermodynamic computers by backpropagation}
\author{Huilin Wang, Weibing Deng}
\date{}\maketitle
Figures, equations, sections and tables in this document carry the prefix S. Unprefixed equation numbers refer to the main text.

\FloatBarrier\section{Model and gradient checks}

For input $u$ and state $z=(h,v)$, the output-to-hidden feedback factor $\eta$ distinguishes the warm start ($\eta=0$) from reciprocal operation ($\eta=1$):

\begin{align}
 f_h&=-h-qh^{\circ3}+Ah+\eta Bv+W_h^\top u+b_h,\nonumber\\
 f_v&=-v-qv^{\circ3}+B^\top h+W_v^\top u+b_v.
 \label{eq:force}
\end{align}

Powers are componentwise. At $\eta=1$, $f_\theta=-\nabla_z V_\theta$ with the potential in main-text Eq.~(2). Along a sampled trajectory the drift Jacobian is

\begin{equation}
 \begin{aligned}
 M_\eta&=\begin{pmatrix}A&\eta B\\B^\top&0\end{pmatrix},\\
 L_n&=\partial_z f_\theta=M_\eta-\operatorname{diag}(1+3qz_n^{\circ2}).
 \end{aligned}
 \label{eq:jacobian}
\end{equation}

For fixed parameters and additive noise, $T_n=I+\Delta t L_n$ carries a displacement forward: $\delta z_{n+1}=T_n\delta z_n$. For the terminal loss,

\[
 \delta\ell=(\lambda^\ell_{n+1})^\top\delta z_{n+1}
 =(T_n^\top\lambda^\ell_{n+1})^\top\delta z_n .
\]

so $T_n^\top$ carries sensitivity backward. At reciprocity, $L_n=-\nabla_z^2V_\theta$; both operations use the curvature at the state actually visited.

\subsection{Gradient derivation and implementation checks}
\label{sec:checks}

With $a=Rz_N$, label $y$, $H$ hidden and $K$ output variables, the terminal loss, terminal state penalty and running force penalty in main-text Eq.~(4) are

\begin{equation}
 \begin{aligned}
 \ell(a,y)&=-a_y+\log\sum_k e^{a_k},\\
 r(z)&=\beta\left(\frac{\|h\|^2}{H}+\frac{\|v\|^2}{K}\right),\\
 c_\theta(z,u)&=\frac{\alpha}{H+K}\|f_\theta(z,u)\|^2.
 \end{aligned}
 \label{eq:lossdefinitions}
\end{equation}

Only the first two set the terminal adjoint; $c_\theta$ enters at every step. Vary the parameters, holding the input, preparation and sampled Gaussian increments fixed. Since the additive noise strength is parameter-independent, differentiating the discrete update gives

\begin{equation}
 \begin{aligned}
 \delta z_{n+1}&=T_n\delta z_n+\Delta t F_n\delta\theta,\\
 T_n&=I+\Delta t\partial_z f_\theta(z_n,u),\\
 F_n&=\partial_\theta f_\theta(z_n,u),\qquad \delta z_0=0.
 \end{aligned}
 \label{eq:tangent}
\end{equation}

The first term propagates an existing displacement; the second injects a new force perturbation. For differentiable drift and loss, a fixed readout, and sufficient integrability to differentiate under the expectation, averaging the derivative over noise realizations gives the gradient of the \emph{discrete} objective~\cite{Mohamed2020MonteCarloGradients}. For alternative stochastic estimators see Refs.~\cite{WarrenAllen2012Malliavin,KlingerRotskoff2025ScoreShifted}.

Pair Eq.~(\ref{eq:tangent}) with the full adjoint $\lambda_{n+1}$ in main-text Eq.~(5). Subtracting the backward update paired with $\delta z_n$ cancels $\lambda_{n+1}^{\top}T_n\delta z_n$, leaving

\begin{equation}
 \begin{aligned}
 &\lambda_{n+1}^\top\delta z_{n+1}-\lambda_n^\top\delta z_n\\
 &\quad=\Delta t\lambda_{n+1}^\top F_n\delta\theta
 -\Delta t(\nabla_z c_\theta)^\top\delta z_n.
 \end{aligned}
 \label{eq:telescoping}
\end{equation}

Summing over $n$ cancels interior boundary terms. The initial displacement vanishes and the final term is the variation of $\ell+r$; the state-dependent cost derivative cancels that in the variation of the running cost. This gives main-text Eq.~(6):

\[
 \partial_{\theta_a}J
 =\mathbb E_{u,y,\xi}\sum_{n=0}^{N-1}\Delta t
 \left[\lambda_{n+1}^{\top}\partial_{\theta_a}f_\theta(z_n,u)
 +\left.\partial_{\theta_a}c_\theta(z_n,u)\right|_{z_n}\right].
\]

A reciprocal coupling $B_{ij}$ changes two forces, by $v_j\,\delta B_{ij}$ on $h_i$ and $h_i\,\delta B_{ij}$ on $v_j$. Their weights are the next-step sensitivities, not equilibrium correlations~\cite{AckleyHintonSejnowski1985BoltzmannMachine,ScellierBengio2017EquilibriumPropagation}. For the terminal loss alone, future noise increments are independent of the present state. Differentiating each continuation from the same state and then averaging gives

\begin{align}
 \mathcal L_n(z;u,y)&=\mathbb E_{\xi_{n:N-1}}[\ell(Rz_N,y)\mid z_n=z,u,y],\nonumber\\
 \nabla_z\mathcal L_n(z;u,y)&=\mathbb E[\lambda^\ell_n\mid z_n=z,u,y].
 \label{eq:conditionalresponse}
\end{align}

Here $\lambda_n^\ell$ excludes both training penalties. For the full objective, write $d=H+K$ and $f_n=f_\theta(z_n,u)$. The two derivatives of the running penalty are

\begin{equation}
 \begin{aligned}
 \nabla_z c_\theta&=\frac{2\alpha}{d}L_n^\top f_\theta,\\
 (\partial_{\theta_a}c_\theta)_{z_n}
 &=\frac{2\alpha}{d}f_\theta^\top\partial_{\theta_a}f_\theta.
 \end{aligned}
 \label{eq:costderivatives}
\end{equation}

The state derivative enters the adjoint recursion with weight $\Delta t$; the explicit derivative at fixed state enters the parameter gradient. The latter and the subsequent path response act on the same force perturbation, with combined weight

\[
 g_n=\Delta t\left(\lambda_{n+1}+\frac{2\alpha}{d}f_n\right).
\]

Writing $g_h,g_v$ for the blocks of $g_n$ and suppressing the step index on $h,v$, the per-step parameter contributions are

\begin{equation}
 \begin{aligned}
 \delta G_{W_h}&=u\,g_h^\top,\qquad\delta G_{W_v}=u\,g_v^\top,\\
 \delta G_B&=\eta g_hv^\top+hg_v^\top,\\
 \delta G_{b_h}&=g_h,\qquad \delta G_{b_v}=g_v,\\
 \delta G_C&=\frac{0.16}{\sqrt{128}}\,
 \operatorname{offdiag}\left[\frac{g_hh^\top+hg_h^\top}{2}\right].
 \end{aligned}
 \label{eq:contractions}
\end{equation}

Both contributions to $G_B$ update one matrix. The last line projects the hidden interaction gradient onto symmetric, off-diagonal couplings [Eq.~(\ref{eq:parameterization})]. Sum over time before averaging over images and noise.

\paragraph{Independent numerical checks.}
At the seed-123 final weights, we tested images 0 (a 7) and 8 (a 5 read as 6) in double precision: $N=60$, $\Delta t=0.025$, noise seed 260927, $\beta=2\times10^{-4}$, and $(\eta,\alpha)=(0,0)$ or $(1,10^{-3})$. Across the four cases the largest relative $L_2$ error of the manual gradient against automatic differentiation was $3.296\times10^{-15}$. A separate centered difference along a unit parameter direction at $\epsilon=10^{-4}$ gave a maximum relative slope error of $2.464\times10^{-7}$. For reciprocal forces, $\max_i |f_i+\partial_{z_i}V|=3.553\times10^{-15}$ at a sampled state.

Six unit tests covered forward/backward implementation agreement, matched initialization with $W_v=0$, pathwise cross-entropy, the potential gradient, the shared-$B$ derivative and a budgeted sparse perturbation. On all four hidden-route checkpoints (three audit images, two paths each), the largest relative $B$-gradient error was $2.66\times10^{-14}$ against automatic differentiation and $2.36\times10^{-6}$ for a directional finite difference. Replaying 100 audit images at each of 16 checkpoints reproduced all 1,600 saved decisions.

\FloatBarrier\section{Response to thermal fluctuations}
\label{sec:marginresponse}

Fix $u,y$ and a rival digit $r$ before drawing the noise. The terminal score difference is $m=w^\top z_N$ with $w=R^\top(e_y-e_r)$. For its state gradient $\mu_n$, $\mu_N=w$ and

\begin{equation}
 \begin{aligned}
 \mu_n&=T_n^\top\mu_{n+1},\\
 \nabla_{\xi_n}m&=\sqrt{2D\Delta t}\,\mu_{n+1}(\xi).
 \end{aligned}
 \label{eq:noisegradient}
\end{equation}

A force pulse and a thermal increment displace the same next state: their first-order readout changes are $\mu_{n+1}^\top\Delta t\,\epsilon e$ and $\mu_{n+1}^\top\sqrt{2D\Delta t}\,\delta\xi_n$, respectively. Let $\mu^0$ denote the sensitivity on the noise-free path. At fixed step size and horizon, under a smooth expansion with integrable remainder,

\begin{equation}
 \operatorname{Var}_\xi(m\mid u)
 =2D\Delta t\sum_n\|\mu^0_{n+1}\|^2+O(D^2),
 \label{eq:localvariance}
\end{equation}

Indeed, for $\sigma=\sqrt{2D\Delta t}$ the linear term is $\sigma\sum_n(\mu^0_{n+1})^\top\xi_n$. Independence gives its variance; its covariance with the quadratic term vanishes by Gaussian sign symmetry, so the first correction is $O(D^2)$. For affine dynamics and linear readout the leading expression is exact.

At finite noise, conditioning on $z_{N-1}$ leaves the independent final increment with variance $2D\Delta t\|w\|^2$. Total variance gives the lower bound. For square-integrable $m$ and noise gradient, the Gaussian Poincar\'e inequality~\cite{Chatterjee2009Poincare} and Eq.~(\ref{eq:noisegradient}) give the upper bound:

\begin{equation}
 \begin{aligned}
 2D\Delta t\|w\|^2
 &\leq\operatorname{Var}_\xi(m\mid u)\\
 &\leq2D\Delta t\,\mathbb E_\xi\sum_n\|\mu_{n+1}(\xi)\|^2.
 \end{aligned}
 \label{eq:variancebounds}
\end{equation}

The upper bound is a population expectation. Rare large excursions under the explicit cubic Euler update can matter; a sample mean measures responses on the paths observed, not the tightness of the bound. Section~\ref{sec:noiseresults} distinguishes this diagnostic from the common-rival audit.

\FloatBarrier\section{Training and evaluation protocols}
\label{sec:training}
\subsection{Reference training and evaluation}

For each reference seed (123--126), we sampled 5,000 images per digit from the official MNIST training set, reserving 200 per digit for validation (48,000 training, 2,000 validation). Final evaluation used all 10,000 official test images. During development four overlapping, class-balanced test subsets (8,000 images per seed) were monitored; their union contained 9,971 distinct test images. The full-test evaluation is retrospective.

For a flattened image $p\in[0,1]^{784}$, the pixel mean $\mu$ and standard deviation $s$ were estimated on training data alone and fixed for all stages and evaluations:

\begin{equation}
 \widetilde u=\frac{p-\mu}{s+10^{-6}},\qquad
 u=\frac{\sqrt{784}\,0.75}{\|\widetilde u\|_2+10^{-6}}\widetilde u.
 \label{eq:preprocessing}
\end{equation}

Independent, centered Gaussian entries initialized $W_h,B,C,W_v$ with standard deviations $0.18,0.18,0.06,0.03$, respectively; both bias vectors used $0.02$. The physical hidden coupling matrix was

\begin{equation}
 A=\frac{0.16}{\sqrt{128}}\left[\frac{C+C^\top}{2}-\operatorname{diag}(C)\right],
 \label{eq:parameterization}
\end{equation}

Training used CPU float32, batches of 256 distinct images, zero initial state, one fresh noise path per image, and gradient-norm clipping at 10. At each stage transition we loaded the selected weights but restarted AdamW~\cite{LoshchilovHutter2019AdamW} (moments 0.9 and 0.999, $\epsilon=10^{-8}$, no AMSGrad). Tables~\ref{tab:stages} and \ref{tab:checkpoints} distinguish the full budgets from the iterations selected by validation. We evaluated the first and last updates and every 200, 150 or 100 updates, respectively, retaining the earliest maximum.

\begin{table}[!htbp]
\caption{Reference training budgets for each 128-hidden chain. Later stages load the preceding validation-selected weights and restart the optimizer. All stages use batch size 256, $N=60$, $\Delta t=0.025$, $D=0.003$, $q=0.25$ and logits $7v_N$. Reciprocal-from-start controls retain these schedules but set $\eta=1$ throughout.}
\label{tab:stages}
\centering
\begin{ruledtabular}
\begin{tabular}{lrrrrrr}
Stage & $\eta$ & Updates & Learning rate & Decay & $\beta$ & $\alpha$ \\\hline
Warm start & 0 & 1000 & 0.003 & $10^{-4}$ & $10^{-4}$ & 0 \\
Reciprocal & 1 & 600 & 0.0015 & $2\times10^{-4}$ & $2\times10^{-4}$ & 0 \\
Force-cost & 1 & 400 & 0.001 & $2\times10^{-4}$ & $2\times10^{-4}$ & $10^{-3}$ \\
\end{tabular}
\end{ruledtabular}
\end{table}

\begin{table}[!htbp]
\caption{Validation-selected local iteration in each reference stage.}
\label{tab:checkpoints}
\centering
\begin{ruledtabular}
\begin{tabular}{rrrr}
Seed & Warm start & Reciprocal & Force-cost \\\hline
123 & 800 & 600 & 400 \\
124 & 1000 & 300 & 300 \\
125 & 1000 & 150 & 300 \\
126 & 1000 & 600 & 200 \\
\end{tabular}
\end{ruledtabular}
\end{table}

For full-test evaluation, we averaged the ten scores $7v_N$ over eight independent paths per image, then took the argmax (batch size 256, NumPy noise seed equal to training seed plus 2026). The examples in main-text Fig.~2(a) are the first correct reading of each digit and the first ten errors in official test order for seed 123.

\subsection{Constraint controls}
\label{sec:constraintmethods}

Four variants used the same stage budgets (Table~\ref{tab:stages}): full model with warm start, full model reciprocal throughout, reciprocal hidden route ($W_v=0$), and direct route only ($H=0$). For seeds 801--804 we matched minibatches, output noise and initial weights on shared connections; penalties applied only to existing coordinates. The fixed, class-balanced split of the official training set was 48,000 training, 2,000 selection and 2,000 audit images; normalization used training data only. At 200-update intervals and stage ends we selected the earliest highest eight-path selection accuracy. All 16 final models were frozen before full-test evaluation. The pairing matches update counts, not parameter counts.

For a sparse-coupling check, each hidden-route model used 32 training images per digit and eight paths per image. We selected 64 of 1,280 entries of $B$ by absolute derivative of mean per-path cross-entropy and stepped along their negative gradient at $\|\Delta B\|_F/\|B\|_F=0.001,0.005,0.02$. Controls selected the largest absolute weights or 64 random entries (eight draws), each using its own restricted negative gradient. All 12 replayed training comparisons lowered loss. On 2,000 audit images with fresh noise paired before/after the change, mean loss shifts were $-1.23\times10^{-4}$, $-2.78\times10^{-4}$ and $+4.08\times10^{-3}$; derivative selection did not consistently outperform either control.

\subsection{Training and matching the operating noise}
\label{sec:noisemethods}
The noise study used a separate class-balanced 48,000/2,000/2,000 training/selection/audit split (split seed 26110453; normalization fitted on training only). The three reciprocal models ($H=128$, direct route retained) shared initial weights and minibatches within seeds 901--905. Training noise was zero throughout, $D=0.5$ throughout, or zero for 1,400 updates followed by $D=0.5$ for 600. Each arm used 2,000 AdamW updates, batches of 256, $N=60$, $\Delta t=0.025$, $\beta=2\times10^{-4}$, $\alpha=10^{-3}$, weight decay $2\times10^{-4}$, clipping at 10 and a linear learning-rate decrease from 0.003 to 0.001. At updates 1,600, 1,800 and 2,000, we evaluated four individual predictions per selection image at $D=0.5$ and retained the earliest highest accuracy. Seeds 904 and 905 repeated the first three seeds' protocol.

At evaluation we fixed $D=0.5$, $\Delta t=0.0125$ and $N=120$. To match mean core heat without selecting on audit accuracy, we varied a single force gain:

\begin{equation}
 f_g(z,u)=-z-qz^{\circ3}+g[M_1z+d_\theta(u)].
 \label{eq:gainforce}
\end{equation}

The local restoring drift is unchanged; scaling both directions of a coupling preserves reciprocity. For each seed, the target was the selection-set mean potential drop divided by $D$ for the throughout-noise model at $g=1$ (four paths per image). A gain grid $0.6,0.8,\ldots,1.6$ and up to 12 bracketing refinements matched all models to within $10^{-3}$ relative error. With gains fixed, each of 2,000 audit images supplied 16 independent single-path predictions. The largest paired heat mismatch on audit data was $0.142\%$. At half the time step, using paired Brownian increments, the accuracy gains over deterministic training remained positive in all five seeds for both protocols.

\FloatBarrier\section{Trajectory diagnostics and paired controls}
\label{sec:results}
\subsection{Full-test outcomes}
\label{sec:constraintresults}
For seeds 123--126 the correct counts were 9,657, 9,648, 9,630 and 9,691 out of 10,000, respectively [main-text Fig.~2(b)]. Figure~\ref{fig:recognition} resolves the errors by digit for seed 123. In the separate architectural control [main-text Fig.~2(c)], the paired hidden-route minus direct-only difference was 4.26 percentage points (descriptive 95\% paired $t$ interval, 3.91 to 4.61; $n=4$). For reciprocal-from-start versus staged full models it was $+0.15$ points (interval, $-0.45$ to $+0.76$).

\begin{inlinefigure}
\centering\includegraphics[width=.48\linewidth]{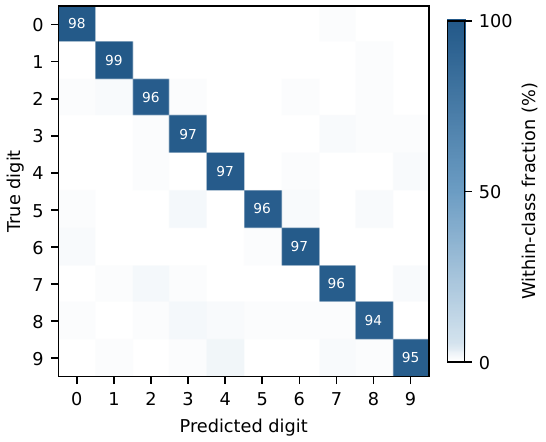}
\caption{\textbf{Which digits were confused?} Each row is normalized by the number of images with that true digit. Diagonal labels are the percentage recognized correctly, rounded to whole percentages; all cells contribute to the total of 9,657 correct decisions and 343 errors (seed 123).}
\label{fig:recognition}
\end{inlinefigure}

\subsection{Weak force pulses on matched noisy trajectories}
\label{sec:pulse}
For each frozen reference classifier, we used the first two validation images of each digit (20 per seed) at $D=0.003$. For each image we drew eight paths and recorded their mean \emph{per-path} terminal cross-entropy $L$; we did not evaluate the loss of averaged scores. A pulse $\epsilon e$ applied during step $n$ displaces $z_{n+1}$ by $\epsilon\Delta t\,e$. On each unperturbed path the backward prediction is $\Delta t\,e^\top\lambda^\ell_{n+1}$. We compared its eight-path mean with the independent forward measurement
\[
 d_{\mathrm{pulse}}(\epsilon)=\frac{L(+\epsilon)-L(-\epsilon)}{2\epsilon}.
\]
Both signs replay exactly the noise of the unperturbed paths, including after the pulse; it is the noise, not the subsequent state, that is held fixed.

Four unit directions chosen independently of the gradient (two hidden, two output) were applied at steps $0,10,25,40,59$. This gives $20\times5\times4=400$ pairs per seed and 1,600 per amplitude. Main-text Fig.~3 shows the full range. Figure~\ref{fig:response}(a) resolves the near-zero region; panel (b) uses \emph{all} 400 pairs per seed. The relative vector error is $\|d_{\mathrm{pulse}}-d_{\mathrm{adj}}\|_2/\|d_{\mathrm{adj}}\|_2$, avoiding division by near-zero individual responses. Its largest value over seeds fell from $3.114\times10^{-7}$ at $\epsilon=10^{-2}$ to $3.115\times10^{-9}$ at $10^{-3}$, consistent with a centered difference.

\begin{inlinefigure}
\centering\includegraphics[width=.91\linewidth]{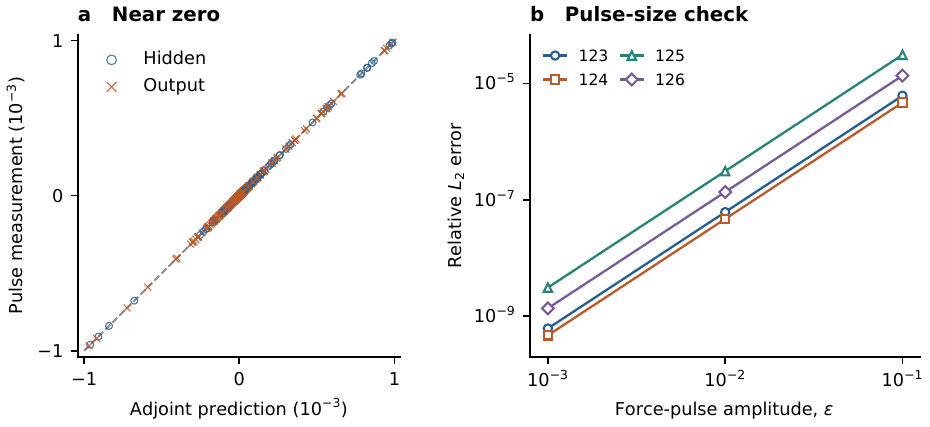}
\caption{\textbf{Resolving weak responses.} (a) At $\epsilon=10^{-2}$, 786 of 800 hidden-direction and 757 of 800 output-direction pairs lie within $\pm10^{-3}$ on both axes. The dashed line denotes equality; overlapping points represent distinct tests. (b) Per-seed error over the full response vector as pulse amplitude varies.}
\label{fig:response}
\end{inlinefigure}

The last hidden pulse is an exact zero, not a detection threshold. The simultaneous Euler updates use the hidden state at the \emph{start} of step 59 to update the outputs. A hidden displacement at its end has no remaining step through which to reach the terminal loss. Both the direct and backward measurements give zero for these 160 cases; earlier hidden pulses can affect the readout.

\newpage
\subsection{The same competing digit across training protocols}
\label{sec:noiseresults}
For each audit image, let $m=a_y-a_r$. In the model-specific analysis, $r$ is each model's highest-scoring incorrect digit in a noise-free run at its selected gain. In the common-rival check, $r$ comes from the paired deterministic control's noise-free run and is used in all three models. In both cases it is fixed \emph{before} scoring the same 16 noisy readouts. We computed the within-image mean and sample variance, averaged each over the 2,000 images, and then compared each trained arm to its deterministic control within seed. Table~\ref{tab:rival} reports the mean of the five paired differences (means) or percentage changes (variances), not a variance pooled across images.

\begin{table}[!htbp]
\centering
\caption{Changing the rival while keeping the logits fixed. A negative $\Delta V$ is a reduction in within-image variance. The last column counts paired seeds with a reduction.}
\label{tab:rival}
\begin{tabular}{llrrc}
\toprule
Training noise & Rival & $\Delta$ mean (logits) & $\Delta V$ (\%) & Seeds lower \\
\midrule
Throughout & Own    & $-0.44$ & $-58.00$ & 5/5 \\
           & Common & $+0.19$ & $-53.87$ & 5/5 \\
Final 600 updates & Own    & $+0.45$ & $-25.21$ & 5/5 \\
                  & Common & $+1.13$ & $-8.08$  & 4/5 \\
\bottomrule
\end{tabular}
\end{table}

Training with noise throughout reduced variance under either definition, but changing the rival reversed the sign of its mean shift. For fine-tuning, the common-rival variance increased by $8.70\%$ in seed 901 despite the decrease on average. Selecting a rival does not change any predicted label: all ten scores still enter the argmax.

The response probe in main-text Fig.~4(c) is a separate measurement, using each model's \emph{own} rival on 60 class-balanced selection images and 64 noisy paths per image. We compared sample variance with the path average of $2D\Delta t\sum_n\|\mu_{n+1}\|^2$ [Eq.~(\ref{eq:variancebounds})]. The latter exceeded the former in 13/15 models; the two negative differences at seed 905 were $-0.153$ and $-0.087$ (jackknife standard errors 0.097 and 0.335, throughout and late noise, respectively). These finite samples describe the operated paths, not a test of the population inequality. In 90 paired-noise, double-precision pulse tests of the \emph{score difference}, the maximum relative vector error was $8.28\times10^{-8}$; the observable in Sec.~\ref{sec:pulse} was instead the terminal classification loss.

\subsection{Readout time, noise strength and time-step resolution}
\label{sec:diagnostics}
Figure~\ref{fig:dynamics} uses the first 50 validation images per digit for each frozen reference classifier, eight paths per image. At $D_0=0.003$, delaying readout from $t=1.5$ to $3$ changed mean eight-path accuracy from $96.70\%$ to $96.45\%$. At fixed $t=1.5$, the five noise levels $D/D_0=0,0.25,1,4,16$ used the same standard-normal draws rescaled for each $D$.

To test numerical resolution at fixed physical time, two images per digit and eight paths per image were integrated to $t_f=1.5$ at $\Delta t=0.025$ and $0.0125$. Each coarse Brownian increment was the sum of the corresponding two fine increments~\cite{Giles2008Multilevel}. The eight-path scores at the two resolutions differed on average by 0.0192--0.0211 logit units across models; no predicted digit changed in the 20 images per seed. This tests resolution at the chosen operating conditions; Euler convergence is not guaranteed for general non-globally Lipschitz drifts~\cite{Hutzenthaler2011EulerDivergence}.

\begin{inlinefigure}
\centering\includegraphics[width=.89\linewidth,height=.45\textheight,keepaspectratio]{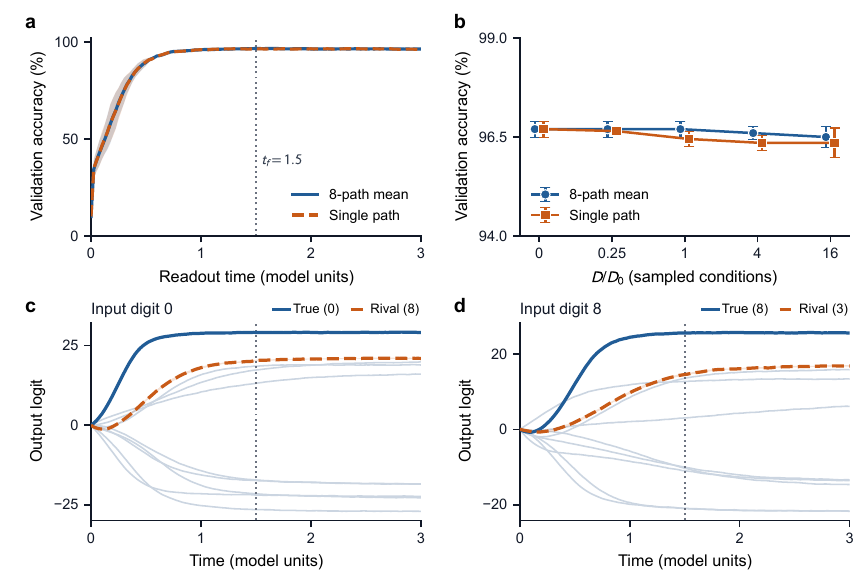}
\caption{\textbf{Formation and operating response of a digit decision.} Retrospective diagnostics of four frozen reference models. (a,b) Accuracy versus readout time and diffusion strength, using chain-specific 500-image validation subsets. Lines and bands show means and between-chain sample SD. The dotted line marks $t_f=1.5$; panel (b) uses categorical spacing and a restricted vertical axis. (c,d) All ten logits for fixed seed-123 inputs 0 and 8. Blue denotes the true class, dashed orange the strongest rival at $t_f$, and gray other classes. Lines are eight-path means; highlighted bands are pathwise SD, not the between-chain SD in (a,b).}
\label{fig:dynamics}
\end{inlinefigure}

\section{Inference-core energy accounting}
\label{sec:energy}

With fixed input and reciprocal couplings there is no protocol work during relaxation. In overdamped stochastic energetics the net heat released to the bath is the endpoint potential drop~\cite{Sekimoto2010StochasticEnergetics,Seifert2012StochasticThermodynamics}. For unit mobility we estimate it on simulated paths as $q_{\rm rel}=[V_\theta(z_0,u)-V_\theta(z_N,u)]/D$ in thermal units (positive for net release). The training penalty $\sum_n\Delta t\,\alpha\|f_n\|^2/(H+K)$ depends on intermediate forces and is not used for this estimate.

At $D=0.003$, archived paths from seeds 123--126 (8,000 test images per seed, eight paths per image) gave $\overline q_{\rm rel}=6.14\times10^5$ per path; the sample SD across the four model means was $2.93\times10^4$. A physical realization preserving the potential-to-noise ratio at 300 K assigns $k_BT_{\rm phys}=4.14\times10^{-21}$ J per thermal unit, or $2.54$ fJ per path. One decision averages eight score vectors, but the eight heat transfers add:

\begin{equation}
 \begin{aligned}
 Q_{\rm core}^{(8)}&=8\overline q_{\rm rel}\,k_BT_{\rm phys}\\
 &\simeq4.91\times10^6 k_BT_{\rm phys}\\
 &\simeq2.03\times10^{-14}\,\mathrm{J}.
 \end{aligned}
 \label{eq:coreheatestimate}
\end{equation}

For the illustrative digital reference~\cite{Whitelam2026TrainingThermodynamic}, $(784\times128+128\times10)\times1\,\mathrm{pJ}=101.632\,\mathrm{nJ}$ per decision. Dividing by Eq.~(\ref{eq:coreheatestimate}) gives $5.0\times10^6$; the ratio scales linearly with the assumed energy per multiply--accumulate. It compares arithmetic only with relaxation only, excluding digital memory and data movement, physical preparation, reset, control and readout, and training on either side. On the separate 500-image validation subsets, one and eight paths gave $96.45\%$ and $96.70\%$ at $D_0,t_f=1.5$.

For comparison in stiffness units, $J_2=1/2$ gives $D/J_2=0.006$ and $\overline q_{\rm rel}D/J_2=3.68\times10^3$; Whitelam's single-path estimate was of order $10^4$ at $k_BT/J_2=1$~\cite{Whitelam2026TrainingThermodynamic}. These are not common calibrations in joules. If digital training incurs an extra cost $\Delta E_{\rm train}>0$ and the complete physical device saves $\delta E_{\rm infer}>0$ per inference at comparable accuracy, amortization requires $M\geq\Delta E_{\rm train}/\delta E_{\rm infer}$ decisions. The core calculation alone does not fix either device-level difference.

\FloatBarrier
\makeatletter
\immediate\write\@auxout{\string\citation{supplementStyle}}
\makeatother
\setlength{\bibsep}{2pt plus .3pt}
\bibliographystyle{apsrev4-2}\bibliography{references,mnist_backprop_full_references,supplement_style}